# Graphical Abstract

## SoRoLily: Coupling Strain-based Models with Unsteady Flow for Soft Robot Simulation

Mohammed Tarnini, Mrunal Kanti Mishra, Tobias Cook, Francesco Giorgio-Serchi, Imran Afgan, Federico Renda

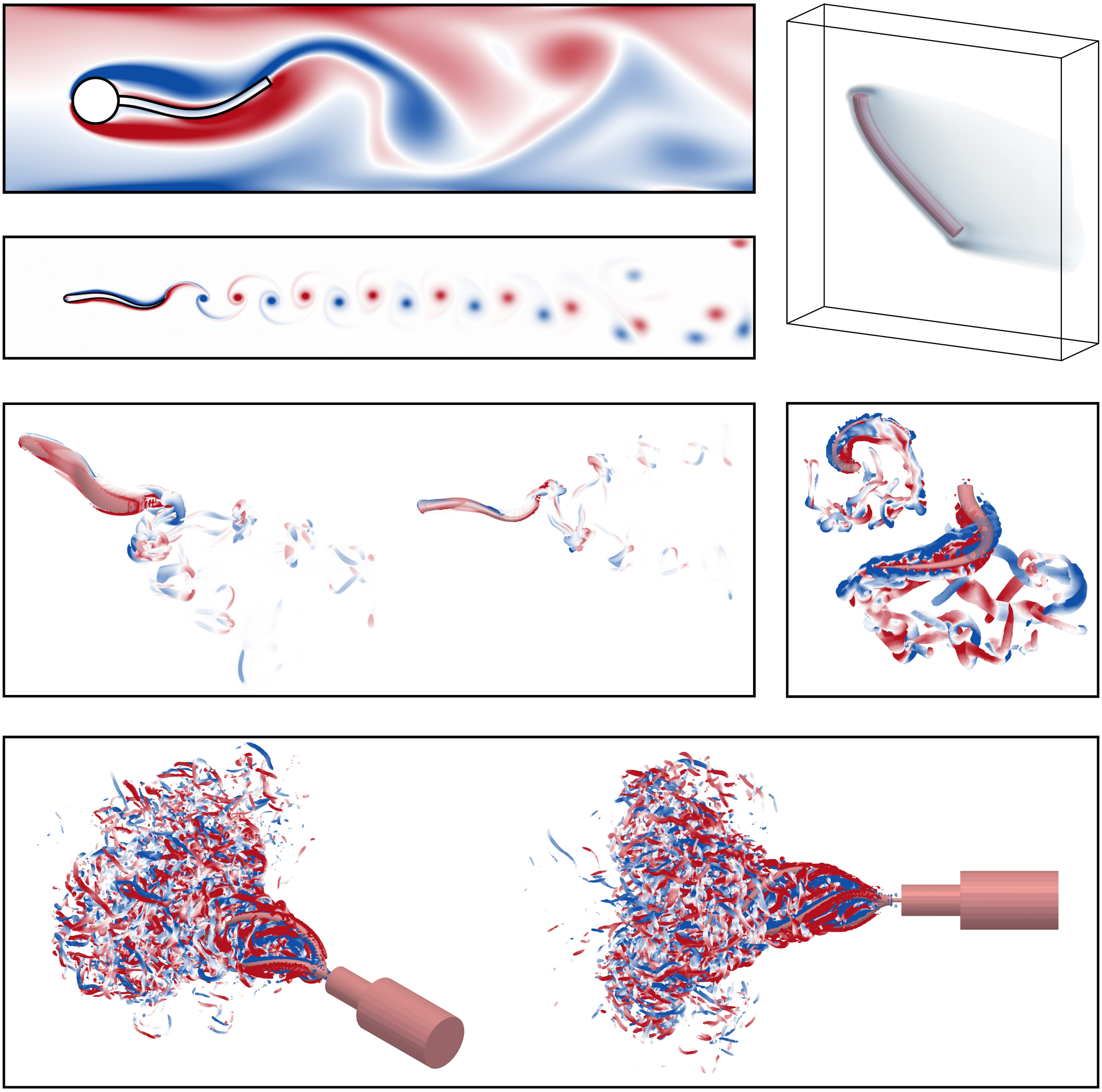

# SoRoLily: Coupling Strain-based Models with Unsteady Flow for Soft Robot Simulation

Mohammed Tarnini[a], Mrunal Kanti Mishra[a,b], Tobias Cook[c], Francesco Giorgio-Serchi[c], Imran Afgan[a,*] and Federico Renda[a,d]

[a] *Department of Mechanical and Nuclear Engineering, Khalifa University, Abu Dhabi, United Arab Emirates*
[b] *Department of Robotics and Automation, Symbiosis Institute of Technology, Symbiosis International (Deemed University), Pune, 412115, Maharashtra, India*
[c] *School of Engineering, The University of Edinburgh, Edinburgh, United Kingdom*
[d] *Khalifa University Center for Autonomous Robotic Systems (KUCARS), Khalifa University, Abu Dhabi, United Arab Emirates*

ABSTRACT

Predicting underwater soft robot behavior requires capturing how actuation, structural compliance, and unsteady flow jointly determine deformation and hydrodynamic loading. We present SoRoLily, a two-way fluid–structure interaction framework coupling strain-based structural dynamics with WaterLily for soft robot simulation in 2D and 3D. Structural deformation is described by a finite strain basis, whose size can be selected independently of the surface sampling used for fluid coupling. A virtual boundary formulation transfers motion and interaction forces between the moving surface and the fixed Eulerian grid, with distributed loads mapped consistently into the structural coordinates. The framework is assessed through passive-deformation and free-swimming benchmarks. In the Turek–Hron FSI2 benchmark, both horizontal and vertical tip-oscillation amplitudes are reproduced with relative errors below 2.3%. Simulations of a rotating flexible flagellum reveal that structural compliance can reverse the direction of axial thrust, with intermediate stiffness producing the largest positive thrust at higher rotational speeds. Experimental comparisons show that the model captures the flagellum's overall three-dimensional deformation, with local differences along the flexible body. A final demonstration on a branched three-flagella robot combines rigid components, multiple deformable links, prescribed rotary actuation, and load-driven translation in a 47-coordinate structural model. At 60 rpm, the predicted mean swimming speed is approximately 13.0 body lengths per minute, in agreement with the reported experimental speed. SoRoLily provides a computational foundation for investigating the coupled dynamics of soft robots and surrounding flows and opens a path towards the design and shape optimization of underwater soft robotic systems.

## 1. Introduction

Fluid-structure interaction (FSI) involving compliant bodies is central to many biological and engineered aquatic systems, where structural deformation and fluid motion evolve through the continuous exchange of momentum (Zhang, Zhang and Huang, 2022; Wang, Tang and Zhang, 2022). The resulting dynamics depend on a two-way coupling: deformation alters the geometry of the fluid boundary and the surrounding flow, while hydrodynamic loading modifies the motion and deformation of the structure. Underwater soft robots exploit this interaction by using deformation to shape hydrodynamic forces. Rapid body contraction can recover energy from the surrounding fluid and enhance jet propulsion (Weymouth, Subramaniam and Triantafyllou, 2015), while propagating bends along a soft arm can reduce resistance during underwater reaching (Liu, Zhu and Wen, 2026). Deformation also provides a means of responding to external flow disturbances, as demonstrated by a soft robotic wing that combines passive compliance with active shape control to mitigate changes in fluid loading (Micklem, Dong, Giorgio-Serchi, Yang, Thornton and Weymouth, 2026). Predicting these coupled responses requires numerical formulations that evolve large structural deformations and the surrounding flow together, with consistent transfer of motion and forces across the fluid–structure interface. These requirements motivate the development of computational methods that balance the physical fidelity of the coupled description with the cost of simulating deformable bodies in two- and three-dimensional flows.

[*] Corresponding author
mohammedtarnini@gmail.com (M. Tarnini); mrunal.mishra@sitpune.edu.in (M.K. Mishra); T.J.Cook@sms.ed.ac.uk (T. Cook); F.Giorgio-Serchi@ed.ac.uk (F. Giorgio-Serchi); imran.afgan@ku.ac.ae (I. Afgan); federico.renda@ku.ac.ae (F. Renda)
ORCID(s): 0009-0004-1731-2024 (M. Tarnini)

A central challenge in simulating FSI involving slender compliant bodies is to capture large rotations and distributed deformation without incurring excessive structural computational cost. Cosserat rod theory provides a geometrically nonlinear continuum framework for these deformations by describing the evolution of a centerline and the orientations of its cross-sections, and has been used to model soft filaments (Gazzola, Dudte, McCormick and Mahadevan, 2018) and complex musculoskeletal architectures (Zhang, Chan, Parthasarathy and Gazzola, 2019). By exploiting slender-body geometry, this description reduces the dimensionality of the structural problem while retaining the kinematics needed to represent three-dimensional motion. Within this framework, strain-based formulations offer a systematic route to a finite-dimensional mechanical model through the parameterization of the distributed strain field. The geometric variable-strain (GVS) approach represents this field using a finite set of stain basis, with their coefficients serving as generalized coordinates (Renda, Armanini, Lebastard, Candelier and Boyer, 2020), while dynamic strain-parameterized formulations preserve geometrically nonlinear kinematics in the resulting equations of motion (Boyer, Lebastard, Candelier and Renda, 2020). This approach has been implemented in the SoRoSim toolbox (Mathew, Hmida, Armanini, Boyer and Renda, 2022) and extended to hybrid soft-rigid systems using global, local, and state-dependent strain parameterizations (Mathew, Feliu-Talegon, Alkayas, Boyer and Renda, 2025a), and has also been adopted recently in SoRoMoX (Stölzle, Gribonval, Feliu-Talegon, Perfetta, Martini, Zhang, Wong, Tarnini, Mathew, Renda et al., 2026). This makes GVS a suitable structural component of the FSI framework, provided that the forces exchanged with the fluid are consistently incorporated into the reduced mechanical description.

The fluid component of FSI requires a description of the unsteady flow and the hydrodynamic stresses acting on the deforming structure. Approximate loading models have supported efficient simulations of eel-like robots (Boyer, Porez, Leroyer and Visonneau, 2008), fish-inspired swimming (Porez, Boyer and Ijspeert, 2014), and soft flagellar propulsion (Armanini, Farman, Calisti, Giorgio-Serchi, Stefanini and Renda, 2021), but do not explicitly resolve the surrounding flow and its evolution. Flow-resolving approaches provide a more detailed description when pressure distributions, viscous effects, and interactions with vortical structures influence the structural response. Recent computational frameworks address this problem through different fluid formulations, including finite-volume solutions of the incompressible Navier–Stokes equations (Lee, Michelis, Katzschmann and Manchester, 2023; Fan, Liu, Wang and Wang, 2026), velocity–vorticity formulations (Tekinalp, Bhosale, Cui, Chan and Gazzola, 2025), and lattice–Boltzmann methods (Li, Zhang, Hou, Ma and Yang, 2026). Physics-constrained neural surrogates provide another approach, predicting flow evolution using a network trained through Navier–Stokes residual minimization rather than precomputed flow solutions, while structural deformation is computed by a separate finite-element solver (Nava, Zhang, Michelis, Du, Ma, Grewe, Matusik and Katzschmann, 2022). These choices introduce different requirements for numerical resolution, time integration, and computational resources, while sharing the need to represent the moving body and exchange information with its structural description.

Immersed boundary methods (IBM) provide a convenient framework for this exchange by representing the fluid on an Eulerian grid and the body through a separate geometric description, allowing substantial motion and deformation without requiring a body-fitted fluid mesh (Mittal and Iaccarino, 2005; Peskin, 2002). Within this family, the treatment of the interface determines how the boundary condition is imposed and how interaction forces are obtained. The Boundary Data Immersion Method (BDIM) incorporates the solid boundary through spatially smoothed governing equations (Weymouth and Yue, 2011), whereas the Virtual Boundary Method (VBM) is a feedback-forcing immersed boundary formulation based on the difference between the body velocity and the fluid velocity sampled at the interface (Goldstein, Handler and Sirovich, 1993). Other interface treatments employ direct forcing (Uhlmann, 2005) or impose boundary constraints within a projection formulation (Taira and Colonius, 2007). Beyond the interface treatment, the coupling strategy determines how the fluid and structural equations are advanced together, with strongly coupled schemes accounting for their mutual dependence within each time step (Goza and Colonius, 2017). For a reduced structural model, the interface treatment must additionally translate distributed interaction forces into generalized loads consistent with the coordinates used to describe deformation. These advantages are accompanied by resolution requirements near the immersed surface, where in regularized forcing formulations, interface smoothing and insufficient resolution of near-surface velocity gradients can affect hydrodynamic force predictions, particularly at higher Reynolds numbers.

Recent FSI frameworks combine these fluid and interface formulations with different structural representations, leading to distinct capabilities for simulating compliant bodies, as summarized in Table 1. Nava et al. (Nava et al., 2022) demonstrate differentiable two-dimensional swimmer optimization using a deformable finite-element model coupled to a neural hydrodynamic surrogate. Aquarium provides analytical differentiation of the coupled dynamics, although its reported implementation uses two-dimensional rigid-body representations, with experimentally prescribed motion in its soft-tail comparison (Lee et al., 2023). Diff-FlowFSI incorporates beam mechanics and GPU-oriented computation, but demonstrates dynamic FSI in two dimensions despite supporting three-dimensional fluid simulations (Fan et al., 2026). DeepFlow-MuJo integrates musculoskeletal multibody dynamics with reinforcement learning, emphasizing the relationship between actuation, body motion, and behavior in aquatic systems (Li et al., 2026). SOPHT provides the closest precedent for the present work, coupling spatially discretized Cosserat rods to resolved flow through VBM and demonstrating two-way interaction, including self-propulsion, in both two and three dimensions (Tekinalp et al., 2025). Taken together, these frameworks highlight the need for a coupled formulation that retains a compact strain-based structural model while resolving three-dimensional fluid–structure dynamics, supports GPU acceleration, and tests its predictive accuracy against experimental measurements of distributed spatial deformation.

**Table 1**
Comparison of state-of-the-art FSI frameworks.

| Framework | Structural model | Fluid model | Interface treatment | FSI dimensions | Flow computation |
| --- | --- | --- | --- | --- | --- |
| (Nava et al., 2022) | Differentiable projective dynamics | Navier–Stokes-informed neural flow surrogate | IBM | 2D | N/A |
| Aquarium (Lee et al., 2023) | Rigid-body model | Navier–Stokes | Constraint-based IBM | 2D | CPU |
| SOPHT (Tekinalp et al., 2025) | Cosserat rods | Navier–Stokes in velocity–vorticity form | Feedback-forcing IBM (VBM) | 2D and 3D | CPU with MPI Parallelization |
| Diff-FlowFSI (Fan et al., 2026) | Euler–Bernoulli beam FEM | Navier–Stokes | IBM | 2D | CPU or GPU |
| DeepFlow-MuJo (Li et al., 2026) | MuJoCo multibody model | Lattice–Boltzmann | IBM | 2D | GPU |
| **SoRoLily** | **Strain-based** | **Navier-Stokes** | **VBM (moving) BDIM (fixed)** | **2D and 3D** | **CPU or GPU** |

The principal contribution of SoRoLily is a two-way coupling formulation and implementation that integrates strain-based structural dynamics with the existing WaterLily fluid solver (Weymouth and Font, 2025). Structural kinematics determine the motion of the fluid–structure interface, while interface forces are projected through structural Jacobians into generalized loads. The formulation allows axial and circumferential surface sampling to be refined independently of the strain basis, separating interface discretization from structural model size. In SOPHT's surface-coupling implementation, axial surface-marker stations follow the rod elements, so increasing the number of stations requires structural mesh refinement and additional structural degrees of freedom (Tekinalp et al., 2025). Structural approximation in SoRoLily is instead assessed independently through strain-basis enrichment. The framework supports simulations in two and three dimensions, with CPU or GPU fluid computation provided by WaterLily's Cartesian-grid finite-volume solver for incompressible viscous flow.

The main contributions of this work are:

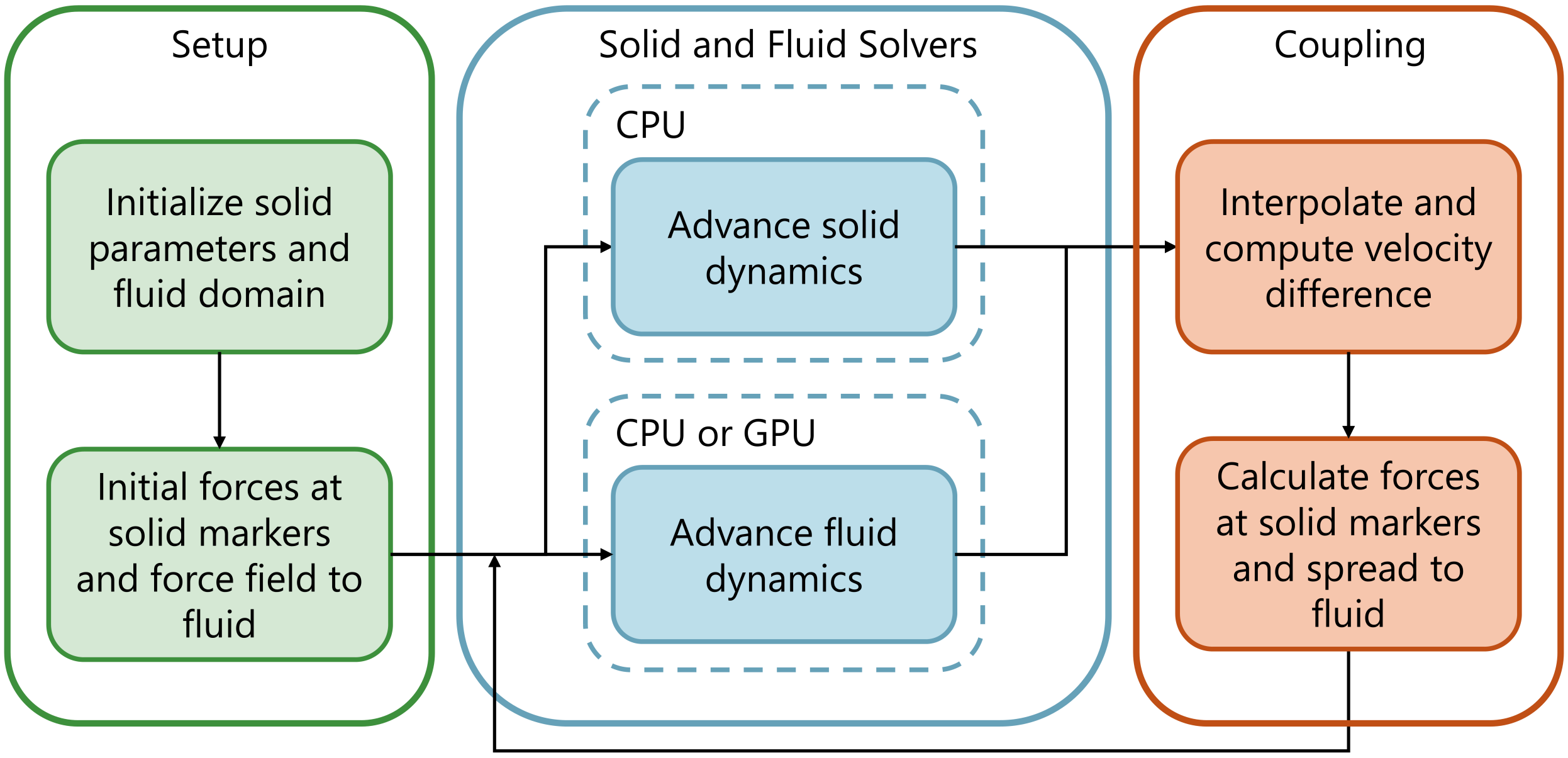

**Figure 1:** SoRoLily workflow for two-way fluid–structure coupling. After initialization, the GVS model advances the solid on the CPU and WaterLily advances the fluid on a CPU or GPU. At each coupling step, fluid velocity is interpolated to the solid markers, interaction forces at the solid markers are calculated from the velocity difference and spread to the fluid.

1. A two-way FSI formulation coupling strain-based structural dynamics with incompressible fluid computation in two and three dimensions, allowing axial and circumferential surface sampling to be refined independently of the structural strain basis.
2. An interface-coupling implementation that maps VBM marker forces into generalized structural loads through structural Jacobians and spreads their equal-and-opposite reactions to the fluid grid. The implementation supports CPU or GPU fluid computation and accommodates stationary rigid boundaries through BDIM, as illustrated in Figure 1.
3. An assessment spanning passive structural responses and active locomotion, using the two-dimensional Turek–Hron FSI2 benchmark, a three-dimensional elastic rod subjected to cross-flow and gravity, and freely swimming fish in two and three dimensions. Comparisons with established reference results assess structural deformation and swimming velocities.
4. An experimental assessment of a rotating flexible flagellum undergoing large three-dimensional deformation, using refraction-corrected four-camera measurements. Phase-matched comparisons quantify marker-position errors along the filament and assess the predicted spatial bending and circumferential sweep beyond a single tip-displacement measure.
5. A demonstration of coupled deformation and locomotion in an articulated rigid–soft swimmer with three flexible flagella, prescribed revolute actuation, and load-driven prismatic motion. The 47-coordinate structural model predicts a mean swimming speed of approximately 13.0 body lengths per minute at 60 rpm, agreeing with the reported experimental speed (AlShehhi, Armanini, Mathew, Feliu-Talegon and Renda, 2024).

The remainder of this paper is organized as follows. Section 2 presents the solid and fluid models and their coupling. Section 3 assesses passive deformation and active locomotion using the Turek–Hron FSI2 benchmark, a three-dimensional rod in cross-flow under gravity, and two- and three-dimensional fish-swimming cases. Section 4 examines flagellar propulsion, beginning with a numerical and experimental assessment of a single rotating flagellum in Section 4.1 and culminating in the branched three-flagella robot in Section 4.2. Section 5 summarizes the findings.

Supplementary Video 1 provides animations of all simulation cases presented in this study, covering the numerical benchmarks, the single rotating flagellum, and the branched three-flagella swimmer.

# 2. Methodology

## 2.1. Continuous Cosserat rod dynamics

The deformation of each soft link is described using geometrically nonlinear Cosserat rod theory, which represents a slender body as a continuous sequence of cross-sections that can translate and rotate along its centerline (Renda et al., 2020; Boyer et al., 2020). The cross-sections are assumed to retain their shape, while the centerline can bend, twist, shear, and extend. Consider a link $i$ parameterized by the reference arc-length coordinate $X_i \in [0, L_i]$. Its configuration, expressed in a fixed spatial frame, is described by

$$\boldsymbol{g_i}(X_i) = \begin{bmatrix} \mathbf{R}_i(X_i) & \mathbf{r}_i(X_i) \\ \mathbf{0}^\top & 1 \end{bmatrix} \in SE(3), \tag{1}$$

where $\mathbf{R}_i(X_i) \in SO(3)$ is the rotation of the cross-section and $\mathbf{r}_i(X_i) \in \mathbb{R}^3$ is the centerline position. The spatial variation of $\boldsymbol{g_i}(X_i)$ is governed by a space twist in body coordinates.

$$\boldsymbol{g_i}'(X_i) = \boldsymbol{g_i}(X_i)\,\hat{\boldsymbol{\xi}}_{b,i}(X_i), \tag{2}$$

where $(\cdot)' = \partial(\cdot)/\partial X_i$ and $\hat{\boldsymbol{\xi}}_{b,i}(X_i) \in \mathfrak{se}(3)$ is the body-frame space twist. It can be written as

$$\hat{\boldsymbol{\xi}}_{b,i}(X_i) = \begin{bmatrix} \tilde{\boldsymbol{k}}_i(X_i) & \mathbf{p}_i(X_i) \\ \mathbf{0}^\top & 0 \end{bmatrix}, \qquad \boldsymbol{\xi}_i(X_i) = \begin{bmatrix} \boldsymbol{k}_i(X_i) \\ \mathbf{p}_i(X_i) \end{bmatrix} \in \mathbb{R}^6, \tag{3}$$

where $\boldsymbol{k}_i$ collects the bending and torsional strains, $\mathbf{p}_i$ collects the shear and axial strains, and $\tilde{\boldsymbol{k}}_i$ is the skew-symmetric matrix associated with $\boldsymbol{k}_i$.

Similarly, the time evolution of $\boldsymbol{g_i}(X_i, t)$ is described by a body-frame velocity twist $\boldsymbol{\eta}_{b,i}(X_i, t) \in \mathbb{R}^6$ via

$$\dot{\boldsymbol{g}}_i(X_i, t) = \boldsymbol{g_i}(X_i, t)\,\hat{\boldsymbol{\eta}}_{b,i}(X_i, t), \tag{4}$$

with

$$\hat{\boldsymbol{\eta}}_{b,i}(X_i, t) = \begin{bmatrix} \tilde{\boldsymbol{\omega}}_i(X_i, t) & \mathbf{v}_i(X_i, t) \\ \mathbf{0}^\top & 0 \end{bmatrix}, \qquad \boldsymbol{\eta}_i(X_i, t) = \begin{bmatrix} \boldsymbol{\omega}_i(X_i, t) \\ \mathbf{v}_i(X_i, t) \end{bmatrix}, \tag{5}$$

where $\boldsymbol{\omega}_i$ and $\mathbf{v}_i$ are the angular and linear velocities of the cross-section (expressed in the body frame).

For clarity, the link index and the body-frame subscript are suppressed below, and all twists and wrenches are expressed in the local cross-section frame unless stated otherwise. For a vector $\mathbf{a} \in \mathbb{R}^3$, the skew-symmetric map satisfies $\tilde{\mathbf{a}}\mathbf{b} = \mathbf{a} \times \mathbf{b}$. With angular components ordered before translational components, the Lie-algebra adjoint and coadjoint operators are

$$\operatorname{ad}_{\boldsymbol{\eta}} = \begin{bmatrix} \tilde{\boldsymbol{\omega}} & \mathbf{0} \\ \tilde{\mathbf{v}} & \tilde{\boldsymbol{\omega}} \end{bmatrix}, \qquad \operatorname{ad}^*_{\boldsymbol{\eta}} = -\operatorname{ad}^\top_{\boldsymbol{\eta}} = \begin{bmatrix} \tilde{\boldsymbol{\omega}} & \tilde{\mathbf{v}} \\ \mathbf{0} & \tilde{\boldsymbol{\omega}} \end{bmatrix}. \tag{6}$$

The operator $\operatorname{ad}_{\boldsymbol{\xi}}$ has the same block structure, with $(\boldsymbol{\omega}, \mathbf{v})$ replaced by $(\boldsymbol{k}, \mathbf{p})$. The sign convention in (6) fixes the meaning of the coadjoint throughout the formulation. Compatibility of the spatial and temporal derivatives of the configuration gives

$$\boldsymbol{\eta}' = \dot{\boldsymbol{\xi}} - \operatorname{ad}_{\boldsymbol{\xi}} \boldsymbol{\eta}. \tag{7}$$

Together with these kinematic relations, the local balance of linear and angular momentum governs the evolution of the rod under internal stresses, actuation, and external loading. Expressed in the local cross-section frame, it takes the form

$$\mathcal{M}\dot{\boldsymbol{\eta}} + \operatorname{ad}^*_{\boldsymbol{\eta}} \mathcal{M}\boldsymbol{\eta} = (\mathbf{F}_{\text{int}} - \mathbf{F}_{\text{a}})' + \operatorname{ad}^*_{\boldsymbol{\xi}}(\mathbf{F}_{\text{int}} - \mathbf{F}_{\text{a}}) + \mathbf{f}_{\text{ext}}, \tag{8}$$

where $\mathcal{M}(X) \in \mathbb{R}^{6 \times 6}$ is the cross-section inertia density matrix, accounting for the translational mass and rotary inertia per unit reference length in the local cross-section frame. A wrench is ordered as $\mathbf{F} = [\mathbf{m}^\top, \mathbf{n}^\top]^\top$, with moment $\mathbf{m}$ and force $\mathbf{n}$. The vectors $\mathbf{F}_{\text{int}}$ and $\mathbf{F}_{\text{a}}$ are the material and internal actuation stress resultants transmitted across a section, respectively, while $\mathbf{f}_{\text{ext}}$ is the external wrench per unit reference length. The coadjoint terms account for momentum transport and wrench balance in the rotating section frame. For linear elasticity with Kelvin–Voigt damping,

$$\mathbf{F}_{\text{int}} = \Sigma(X)\left(\boldsymbol{\xi} - \boldsymbol{\xi}_0\right) + \Upsilon(X)\dot{\boldsymbol{\xi}}, \tag{9}$$

where $\boldsymbol{\xi}_0$ is the stress-free reference strain, and $\Sigma$ and $\Upsilon$ are the sectional stiffness and viscous damping matrices. The material law is linear in strain, while the configuration and momentum balances retain the nonlinear geometry. Base kinematics and terminal wrenches complete the continuous model; a clamped base has prescribed pose, and an unloaded free end has zero net transmitted wrench. Planar cases follow by retaining the in-plane translational components and the angular component normal to the plane.

## 2.2. Discrete strain-based dynamics and time integration

The GVS approach approximates the continuous strain field using a finite set of generalized coordinates $\mathbf{q}_i(t) \in \mathbb{R}^{n_i}$:

$$\boldsymbol{\xi}_i(X_i, t) = \boldsymbol{\xi}_{i,0}(X_i) + \sum_{k=1}^{n_i} \boldsymbol{\Phi}_{i,k}(X_i) q_{i,k}(t) \equiv \boldsymbol{\xi}_{i,0}(X_i) + \boldsymbol{\Phi}_i(X_i)\mathbf{q}_i(t). \tag{10}$$

The columns $\boldsymbol{\Phi}_{i,k} \in \mathbb{R}^6$ are prescribed strain basis functions. They depend only on $X_i$, giving the *independent-basis* GVS formulation (Mathew, Feliu-Talegon, Alkayas, Boyer and Renda, 2025b). In this work, global Legendre polynomial bases are used over each link span for the selected strain components. The structural coordinates therefore describe strain modes, and their number can be chosen independently of the number of surface markers used for fluid coupling.

Given the strain coefficients, the configuration is reconstructed by integrating (2) along the link. The implementation uses a recursive Magnus-expansion scheme,

$$g_{is}(X_i + h, t) = g_{is}(X_i, t) \exp\left(\hat{\Omega}(h)\right), \tag{11}$$

where $g_{is}$ denotes the section pose in the spatial frame and $\hat{\Omega}(h)$ approximates the integrated strain twist over an interval of reference length $h$. This spatial reconstruction preserves the rigid-transformation structure of each cross-section pose.

Before projecting the dynamics, the section velocity must be related to the generalized velocities. Let $\mathbf{q} \in \mathbb{R}^n$ collect the coordinates of the full linkage, including base or joint coordinates where present, and let $\Phi_i \in \mathbb{R}^{6 \times n}$ denote the link strain basis embedded in this coordinate space. Since $\dot{\boldsymbol{\xi}}_i = \Phi_i \dot{\mathbf{q}}$, substituting the velocity relation $\boldsymbol{\eta}_i = J_i \dot{\mathbf{q}}$ into (7) gives the body-frame geometric Jacobian equation

$$J_i' = \Phi_i - \operatorname{ad}_{\boldsymbol{\xi}_i} J_i, \qquad J_i(X_i, \mathbf{q}) \in \mathbb{R}^{6 \times n}. \tag{12}$$

Its base value is set by the upstream joint and link kinematics and is zero for a fixed clamp. Equivalently,

$$J_i(X_i) = \operatorname{Ad}_{g_{is}(X_i)}^{-1} \left[ \operatorname{Ad}_{g_{is}(0)} J_i(0) + \int_0^{X_i} \operatorname{Ad}_{g_{is}(s)} \Phi_i(s)\, ds \right], \tag{13}$$

where the adjoint map for $g = [R, \mathbf{r}; \mathbf{0}^\top, 1]$ is

$$\operatorname{Ad}_g = \begin{bmatrix} R & \mathbf{0} \\ \tilde{\mathbf{r}} R & R \end{bmatrix}. \tag{14}$$

The implementation evaluates the Jacobian recursively together with the Magnus-based forward kinematics. The section velocity and acceleration then satisfy

$$\boldsymbol{\eta}_i = J_i \dot{\mathbf{q}}, \qquad \dot{\boldsymbol{\eta}}_i = J_i \ddot{\mathbf{q}} + \dot{J}_i \dot{\mathbf{q}}, \tag{15}$$

where $\dot{J}_i$ is the total time derivative along the motion.

Once the Jacobian has been obtained, D'Alembert's principle is applied to project the continuous momentum balance onto the generalized coordinates. For independent strain bases, this yields

$$M(\mathbf{q})\ddot{\mathbf{q}} + C(\mathbf{q}, \dot{\mathbf{q}})\dot{\mathbf{q}} + D\dot{\mathbf{q}} + K\mathbf{q} = \boldsymbol{\tau}_{\mathrm{a}} + \boldsymbol{\tau}_{\mathrm{ext}}, \tag{16}$$

with the soft-link contributions

$$\begin{aligned}
M &= \sum_i \int_0^{L_i} J_i^\top \mathcal{M}_i J_i \, dX_i, \\
C &= \sum_i \int_0^{L_i} J_i^\top \left( \mathcal{M}_i \dot{J}_i + \mathrm{ad}^*_{\boldsymbol{\eta}_i} \mathcal{M}_i J_i \right) dX_i, \\
K &= \sum_i \int_0^{L_i} \Phi_i^\top \Sigma_i \Phi_i \, dX_i, \qquad D = \sum_i \int_0^{L_i} \Phi_i^\top \Upsilon_i \Phi_i \, dX_i.
\end{aligned} \tag{17}$$

Here, $M$ is the generalized mass matrix, $C\dot{\mathbf{q}}$ contains Coriolis and centrifugal terms, and $K\mathbf{q}$ and $D\dot{\mathbf{q}}$ are the elastic and viscous restoring loads. The spatial integrals are evaluated by numerical quadrature. The generalized actuation $\boldsymbol{\tau}_{\mathrm{a}}$ includes the projection of the actuation stress resultants and any joint actuation. Distributed external wrenches contribute $\sum_i \int_0^{L_i} J_i^\top \mathbf{f}_{\mathrm{ext},i} \, dX_i$, while concentrated section wrenches contribute $J_i^\top \mathbf{F}$. Their sum forms $\boldsymbol{\tau}_{\mathrm{ext}}$, including gravity and the hydrodynamic loads exchanged with the fluid solver. Rigid links, where present, contribute their integrated inertia and applied wrenches through the corresponding Jacobians.

For time integration, the structural state is $\mathbf{y} = [\mathbf{q}^\top, \dot{\mathbf{q}}^\top]^\top$. For unconstrained coordinates, (16) is written as the first-order system

$$\dot{\mathbf{y}} = \begin{bmatrix} \dot{\mathbf{q}} \\ M(\mathbf{q})^{-1} \left[ \boldsymbol{\tau}_{\mathrm{a}} + \boldsymbol{\tau}_{\mathrm{ext}} - C(\mathbf{q}, \dot{\mathbf{q}})\dot{\mathbf{q}} - D\dot{\mathbf{q}} - K\mathbf{q} \right] \end{bmatrix}. \tag{18}$$

The inverse in this expression denotes a linear solve; the mass matrix is not explicitly inverted. When some joint motions are prescribed, their positions, velocities, and accelerations are supplied by the actuation law, and the dynamic system is partitioned to solve for the remaining accelerations and unknown actuator efforts. The structural equations are advanced on the CPU using the implicit, variable-order, quasi-constant-step numerical differentiation formula solver `QNDF` from `OrdinaryDiffEqBDF.jl`. The solver selects internal time steps adaptively and advances to successive coupling times, separated by the coupling time step $\Delta t_c$. The hydrodynamic generalized load is held fixed during each coupling interval and refreshed at the next interface exchange, while structural inertia, elastic and damping forces, and time-dependent actuation are evaluated during the solid integration. Thus the implicit structural integration is embedded in the partitioned fluid–structure update described below.

## 2.3. Fluid dynamics

The fluid is modeled as an incompressible Newtonian medium with constant density $\rho_f$ and dynamic viscosity $\mu_f$. Figure 2(a) illustrates the computational setting, where $\Sigma$ denotes the fixed background domain and $\Omega(t)$ denotes the region occupied by the deformable body, bounded by the surface $\partial\Omega(t)$. Although the physical fluid lies outside the body in $\Sigma \setminus \Omega(t)$, the immersed formulation extends the velocity and pressure fields throughout $\Sigma$, allowing the fluid equations to be solved on a fixed Eulerian grid as the body moves and deforms. The effect of the body on the flow is represented through a distributed interaction force, giving the following forced form of the incompressible Navier–Stokes equations:

$$\nabla \cdot \mathbf{u} = 0, \qquad \mathbf{x} \in \Sigma, \tag{19}$$

$$\frac{\partial \mathbf{u}}{\partial t} + \nabla \cdot (\mathbf{u} \otimes \mathbf{u}) = -\frac{1}{\rho_f} \nabla p + \nu_f \nabla^2 \mathbf{u} + \frac{\mathbf{f}_{\mathrm{ext}}}{\rho_f}, \qquad \mathbf{x} \in \Sigma, \tag{20}$$

where $\mathbf{u}(\mathbf{x}, t)$ and $p(\mathbf{x}, t)$ denote the fluid velocity and pressure, respectively, and $\nu_f = \mu_f / \rho_f$ is the kinematic viscosity. The interaction with the soft body enters as a distributed acceleration,

$$\mathbf{a}_{\mathrm{ext}} = \frac{\mathbf{f}_{\mathrm{ext}}}{\rho_f}, \tag{21}$$

where $\mathbf{f}_{\text{ext}}$ is the regularized force per unit volume exerted by the body on the fluid and distributed onto the background grid. The notation $\mathbf{x} \in \Sigma$ in Eqs. (19) and (20) denotes the domain of the immersed numerical solution, rather than only the physical fluid exterior to $\Omega(t)$. When stationary rigid boundaries are present, their effect on the flow is imposed using BDIM, which combines the fluid and solid governing equations through a smoothing kernel across the interface. The reader is referred to (Weymouth and Yue, 2011) for more details about the formulation.

The governing equations are solved using WaterLily.jl (Weymouth and Font, 2025) on a fixed, uniform Cartesian grid with a staggered marker-and-cell (MAC) arrangement, illustrated in Figure 2(b). Pressure is stored at cell centers, while each velocity component is stored at the center of the cell face normal to its direction. In two dimensions, these locations correspond to $p_{i,j}$, $u_{i+\frac{1}{2},j}$, and $v_{i,j+\frac{1}{2}}$ for pressure and the horizontal and vertical velocity components, respectively. This arrangement places the normal velocities directly on the faces used to evaluate the discrete mass fluxes, while pressure differences between neighboring cell centers provide the corresponding face-normal pressure gradients. The same arrangement extends to three dimensions, with the third velocity component stored on the faces normal to the $z$ direction. A finite-volume formulation is used, with second-order central differences for the pressure gradient and viscous terms and a flux-limited QUICK scheme for convective transport. The fluid solver follows the implicit large-eddy simulation (ILES) approach described for WaterLily, in which numerical dissipation associated with the flux-limited convective discretization provides an implicit treatment of unresolved-scale dissipation without an explicit subgrid-scale model (Weymouth and Font, 2025; Margolin, Rider and Grinstein, 2006). This numerical strategy supports the development and assessment of the present coupling framework, with accuracy evaluated through grid-refinement studies, numerical benchmarks, and experimental comparisons of deformation and locomotion. These assessments provide evidence for the reported coupled responses, while detailed turbulence statistics and complete resolution of near-surface flow scales remain outside the scope of the present study.

The fluid solver advances the velocity using an explicit, second-order predictor-corrector scheme, with a pressure projection after each stage. Let $\Delta t_f$ denote the fluid time step and define the discrete convection-diffusion operator as

$$\mathcal{L}(\mathbf{u}) = -\nabla \cdot (\mathbf{u} \otimes \mathbf{u}) + \nu_f \nabla^2 \mathbf{u}, \tag{22}$$

During a coupling interval, the calculated acceleration field $\mathbf{a}_{\text{ext}}$ is held fixed and supplied to both fluid stages. The following equations describe the updates in fluid regions away from fixed immersed boundaries.

### *2.3.1. Predictor Stage*

Starting from the divergence-free velocity $\mathbf{u}(t)$, an intermediate predictor velocity $\widetilde{\mathbf{u}}_{\text{pred}}$ is calculated using the convection–diffusion operator and the prescribed interaction acceleration $\mathbf{a}_{\text{ext}}$, which is held fixed during the fluid update:

$$\widetilde{\mathbf{u}}_{\text{pred}} = \mathbf{u}(t) + \Delta t_f \left[ \mathcal{L}\big(\mathbf{u}(t)\big) + \mathbf{a}_{\text{ext}} \right]. \tag{23}$$

The predictor pressure $p_{\text{pred}}$ is obtained by solving

$$\nabla^2 p_{\text{pred}} = \frac{\rho_f}{\Delta t_f} \nabla \cdot \widetilde{\mathbf{u}}_{\text{pred}}. \tag{24}$$

The intermediate velocity is then projected onto a divergence-free field:

$$\mathbf{u}_{\text{pred}} = \widetilde{\mathbf{u}}_{\text{pred}} - \frac{\Delta t_f}{\rho_f} \nabla p_{\text{pred}}. \tag{25}$$

### *2.3.2. Corrector Stage*

The convection–diffusion operator $\mathcal{L}$ is reevaluated using the projected predictor velocity $\mathbf{u}_{\text{pred}}$. The same interaction acceleration $\mathbf{a}_{\text{ext}}$ is added, and the intermediate corrector velocity is calculated as

$$\widetilde{\mathbf{u}}_{\text{corr}} = \frac{1}{2} \left\{ \mathbf{u}(t) + \mathbf{u}_{\text{pred}} + \Delta t_f \left[ \mathcal{L}(\mathbf{u}_{\text{pred}}) + \mathbf{a}_{\text{ext}} \right] \right\}. \tag{26}$$

A second pressure projection is performed with an effective interval $\Delta t_f/2$. The corrector pressure $p_{\text{corr}}$ is obtained by solving

$$\nabla^2 p_{\text{corr}} = \frac{2\rho_f}{\Delta t_f} \nabla \cdot \widetilde{\mathbf{u}}_{\text{corr}}. \tag{27}$$

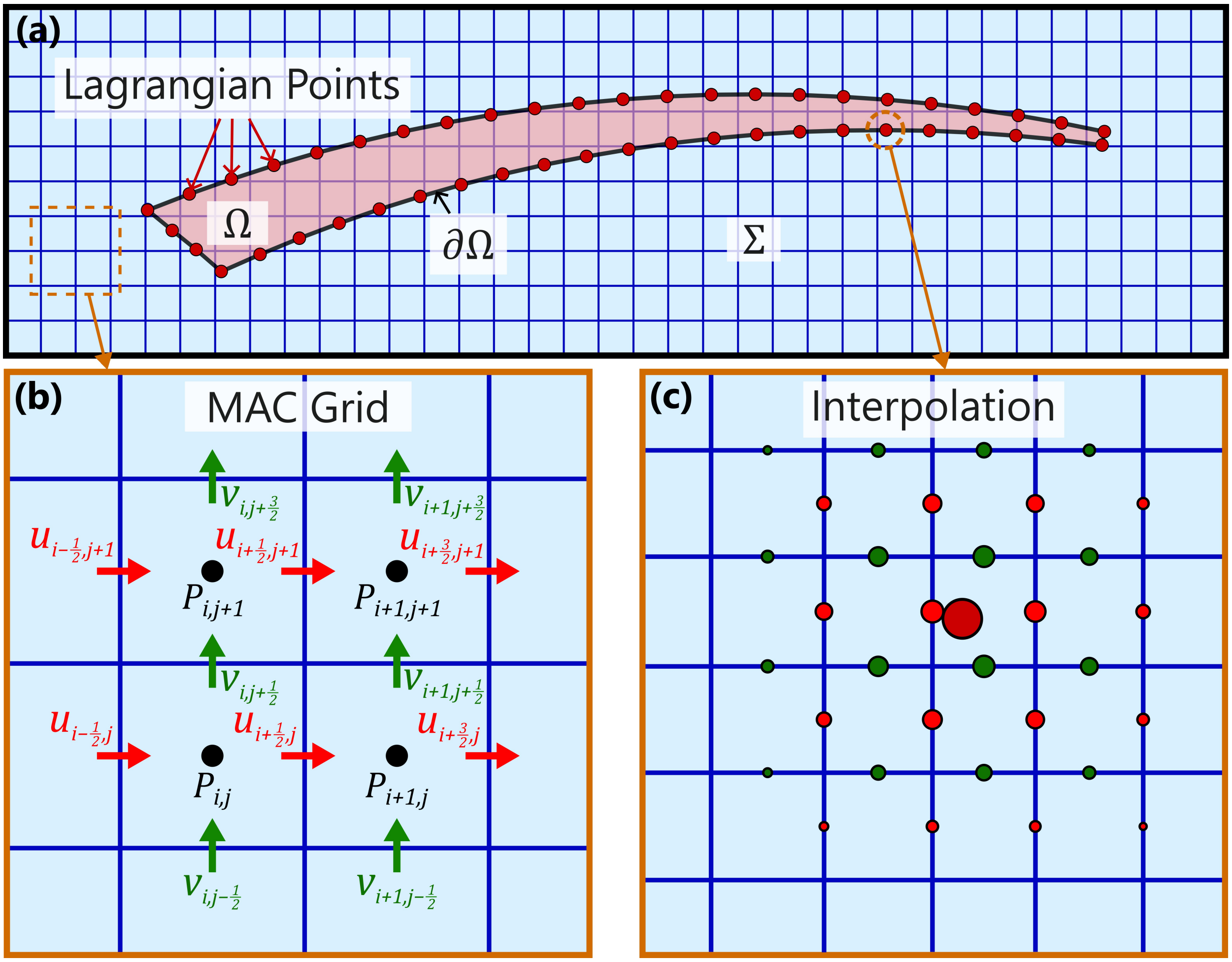

**Figure 2:** Eulerian and Lagrangian representations used in the immersed fluid–structure formulation. (a) Deformable body domain $\Omega(t)$ and its surface $\partial\Omega(t)$ within the fixed computational domain $\Sigma$. Red markers denote Lagrangian surface points, and blue lines denote the background Eulerian grid. (b) Staggered MAC arrangement, with pressure at cell centers and velocity components at the corresponding face centers. (c) Interpolation of staggered-grid velocity components to a Lagrangian surface point.

The velocity at the end of the fluid time step is then

$$\mathbf{u}(t + \Delta t_f) = \widetilde{\mathbf{u}}_{\text{corr}} - \frac{\Delta t_f}{2\rho_f} \nabla p_{\text{corr}}. \tag{28}$$

The interaction acceleration therefore contributes directly to both intermediate momentum updates, while the pressure projections enforce incompressibility. The pressure Poisson systems are solved using a geometric multigrid method where external velocity boundary conditions are imposed during the predictor and corrector updates and reapplied after each projection.

The fluid time step is restricted by advective and viscous stability limits. The advective restriction is evaluated using the maximum outgoing velocity flux over the physical interior cells, including contributions from boundary faces. Each accepted step is additionally limited to reach the next prescribed synchronization time. Domain dimensions, grid resolution, reference scales, and initial and external boundary conditions are specified separately for each simulation case. The fixed fluid Eulerian grid permits simulation of the fluid around the deforming structure without mesh deformation or remeshing.

## 2.4. Fluid–Structure Coupling

The GVS structural model and the Eulerian fluid solver exchange motion and loading through Lagrangian points distributed over the body surface $\partial\Omega(t)$. These points move with the structure, while the background fluid grid remains fixed. In three dimensions, the surface is sampled using cross-sectional rings with points distributed around each circumference; in two dimensions, each section is represented by points on the two opposing surfaces. The surface sampling determines where information is exchanged with the fluid and is selected separately from the strain basis defining the structural generalized coordinates.

For a surface point $a$ attached to section $k$, its position and velocity follow from the GVS kinematics:

$$
\begin{aligned}
\mathbf{x}_a &= \mathbf{r}_k + \mathbf{R}_k \boldsymbol{\rho}_a, \\
\mathbf{U}_{b,a} &= \mathbf{R}_k \left( \mathbf{v}_k + \boldsymbol{\omega}_k \times \boldsymbol{\rho}_a \right).
\end{aligned}
\tag{29}
$$

Here, $\mathbf{r}_k$ and $\mathbf{R}_k$ describe the position and orientation of the section, and $\boldsymbol{\rho}_a$ is the fixed offset of the point from its centre, expressed in the local section frame. The local angular and translational velocities are obtained from the same body-frame Jacobian used in the structural formulation:

$$
\begin{bmatrix} \boldsymbol{\omega}_k \\ \mathbf{v}_k \end{bmatrix} = \mathbf{J}_k(\mathbf{q})\dot{\mathbf{q}}. \tag{30}
$$

The point velocity therefore includes both translation of the section and rotation about its centre. Corresponding planar expressions are used in two dimensions.

Because the MAC grid stores the velocity components at different face locations, each component is interpolated separately to the Lagrangian surface point. In two dimensions, the horizontal and vertical fluid velocities at point $a$ are calculated as

$$
\begin{aligned}
u_a &= \sum_j w^u_{aj} u_j, \\
v_a &= \sum_j w^v_{aj} v_j.
\end{aligned}
\tag{31}
$$

Here, $u_j$ and $v_j$ are the horizontal and vertical velocities stored at their respective Eulerian faces. The weights $w^u_{aj}$ and $w^v_{aj}$ describe the contribution of each neighboring face value to the velocity at point $a$. Different weights are required because the two components are stored at different locations, as illustrated in Figure 2(c). The interpolated components form the fluid velocity vector $\mathbf{U}_{f,a} = [u_a, v_a]^\top$. In three dimensions, the third component is interpolated in the same manner from the faces normal to the $z$ direction.

The weights are constructed from the four-point regularized Peskin kernel (Peskin, 2002). The one-dimensional kernel values are multiplied across the coordinate directions, giving a compact interpolation neighborhood spanning up to four grid locations in each direction. For each point and velocity component, the weights are normalized by their sum so that a spatially uniform velocity is reproduced exactly. The neighborhoods and weights are updated as the surface moves. This construction accounts explicitly for staggered velocity storage without first transferring the fluid velocity to a collocated grid.

The Virtual Boundary Method generates interaction forces from the velocity difference between the fluid and the moving body surface (Goldstein et al., 1993). At each Lagrangian point, this difference is defined as $\Delta\mathbf{u}_a = \mathbf{U}_{f,a} - \mathbf{U}_{b,a}$. The force exerted by the fluid on the solid is then

$$
\mathbf{F}_a(t) = A_a \left[ \alpha \int_0^t \Delta\mathbf{u}_a(\tau)\, d\tau + \beta \Delta\mathbf{u}_a(t) \right], \tag{32}
$$

where $\alpha$ and $\beta$ are nonnegative integral and proportional feedback coefficients, respectively. The surface quadrature weight $A_a$ represents the area associated with the point in three dimensions, or the boundary length per unit out-of-plane depth in two dimensions. Unlike the interpolation weights, which distribute information between grid locations, these quadrature weights account for the portion of the body surface represented by each point and convert the interaction traction into a point force. The accumulated velocity mismatch is initialized to zero and advanced using a first-order time integration over successive coupling intervals. Fluid and structural velocities are expressed in consistent physical units before evaluating the feedback force. The point forces are then assembled into the loading required by the reduced structural model. For each section, the forces are transformed into its local frame and summed to obtain a resultant force $\mathbf{f}_k$. Their moments about the section centre are calculated from the point offsets and summed to obtain $\mathbf{m}_k$. The resulting section wrenches are mapped to the generalized coordinates through the Jacobian transpose:

$$\boldsymbol{\tau}_{\text{ext}} = \sum_k \mathbf{J}_k^\top \begin{bmatrix} \mathbf{m}_k \\ \mathbf{f}_k \end{bmatrix}. \tag{33}$$

This mapping follows the virtual-work relation between section motion and generalized motion, incorporating both the forces and the moments generated by surface loading. In two dimensions, each wrench contains one moment and two force components. The resulting vector supplies the hydrodynamic contribution to $\tau_{\text{ext}}$ in Eq. (16).

The equal-and-opposite interaction forces are applied to the fluid using the same weights employed for velocity interpolation. For each component, the force density at an Eulerian face is

$$f_{\text{ext},j} = -\frac{1}{(\Delta x)^d} \sum_a w_{aj} F_a, \qquad d \in \{2, 3\}, \tag{34}$$

where $\Delta x$ is the uniform grid spacing, $d$ is the spatial dimension, and $F_a$ denotes the corresponding component of the point force. Division by the cell measure $(\Delta x)^d$ converts the distributed point forces into force density, with the two-dimensional expression interpreted per unit out-of-plane depth. The force density is divided by $\rho_f$ to obtain the acceleration supplied to the fluid solver in Eq. (21). Reusing the interpolation weights provides a discrete transpose relation between interpolation and spreading, while their normalization ensures equal-and-opposite total interaction forces on the fluid and structure. The coupling is advanced using an explicit partitioned procedure. Between prescribed synchronization times, the structural and fluid solvers advance with their interaction loads held fixed. At the next synchronization time, the surface positions and velocities are reconstructed, the interpolation neighborhoods are updated, and the new velocity mismatch is used to calculate the subsequent interaction loads. This sequence closes the two-way exchange between structural deformation and the surrounding flow.

## 3. Numerical Benchmark Assessment

The coupled formulation is assessed through a sequence of benchmarks that examine distinct aspects of fluid–structure interaction. The two-dimensional Turek–Hron FSI2 case tests the reproduction of sustained, flow-induced structural oscillations in the wake of a rigid obstacle. The three-dimensional rod case examines large deformation under the combined action of cross-flow, gravity, and elastic restoring forces. The assessment then extends to actively driven, freely swimming bodies in two and three dimensions, where propulsion develops through the interaction between body deformation and the surrounding fluid. This progression evaluates the framework across supported and freely moving structures, passive and active responses, and planar and spatial flow configurations.

The comparisons focus on response quantities that characterize the coupled dynamics: tip-oscillation amplitudes for the Turek–Hron benchmark, inclination angle for the rod, and swimming velocities for the fish. Published numerical results, an empirical correlation, and experimental measurements provide independent references for the corresponding cases. Flow visualizations complement these comparisons by illustrating the motion of the immersed bodies and the wakes they generate. Fluid-grid sensitivity is assessed separately in Appendix A. The geometry, material properties, boundary conditions, and discretization parameters are specified for each case below.

Except for the branched three-flagella case in Section 4.2 which used HPC with 128 GB RAM and NVIDIA h200 with 141 GB of device memory, simulations were performed on a laptop equipped with an Intel Core i7-10875H processor, 32 GB of RAM, and an NVIDIA GeForce RTX 2080 SUPER Max-Q GPU with 8 GB of device memory. Typical wall-clock runtimes for these laptop runs ranged from a few minutes to several hours, depending on the case, numerical resolution, and simulated duration.

### 3.1. Two-Dimensional Turek–Hron FSI2 Benchmark

We first assess the ability of SoRoLily to capture the coupled interaction between a deformable body, a stationary rigid obstacle, and the surrounding fluid using the FSI2 benchmark of (Turek and Hron, 2006). The configuration consists of an elastic plate clamped to the downstream side of a fixed rigid cylinder in a two-dimensional channel, as illustrated in Figure 3(a). The cylinder has a diameter of $D = 0.1\,\text{m}$, while the plate has a length of $L = 3.5D$ and a thickness of $w = 0.2D$. The cylinder centre is located at $(0.2, 0.2)\,\text{m}$ in a channel of height $H = 0.41\,\text{m}$. The upstream end of the plate is fixed, while its downstream end is free to deform under hydrodynamic loading.

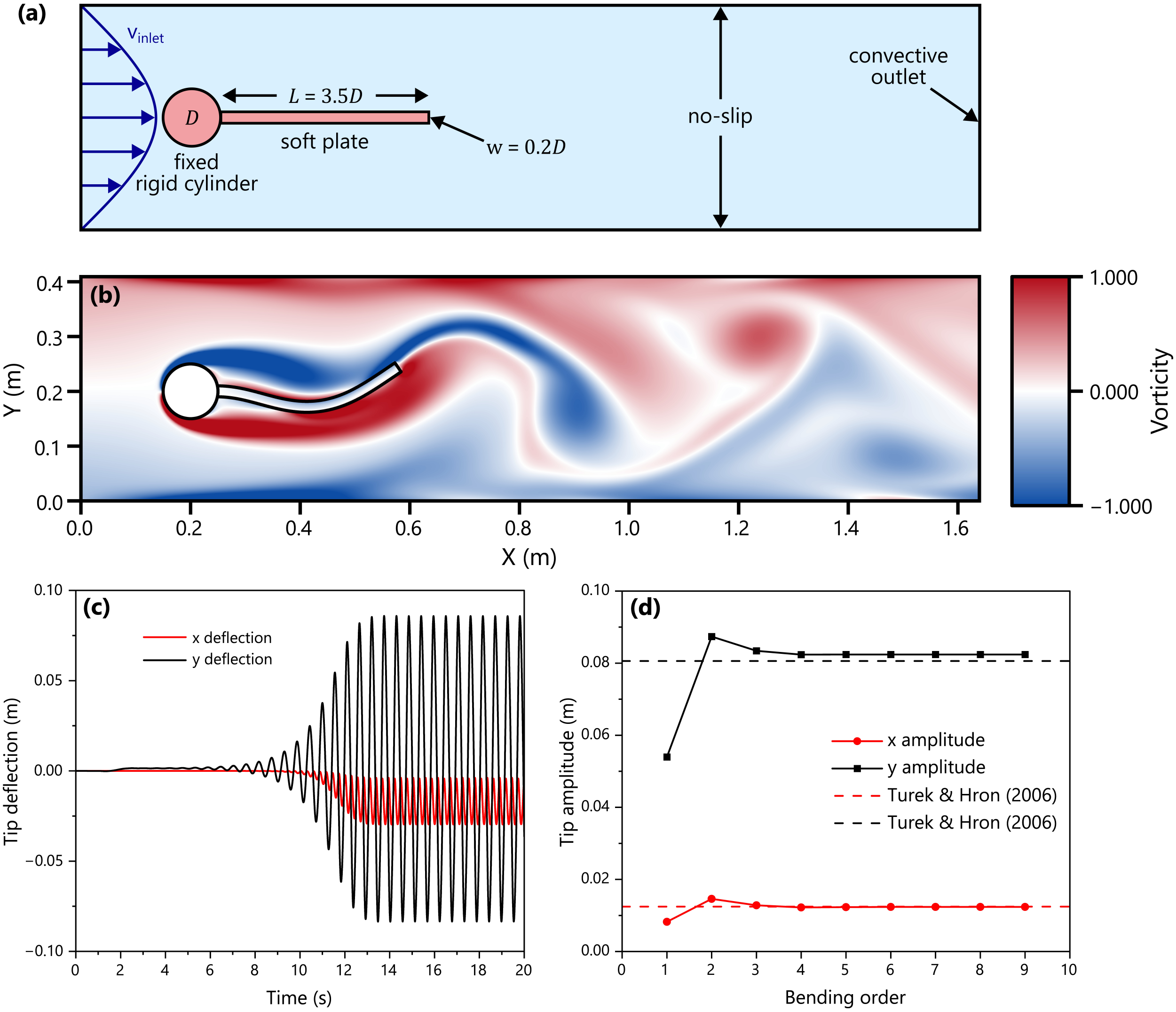

**Figure 3:** Two-dimensional Turek and Hron FSI2 benchmark. (a) Configuration and boundary conditions for an elastic plate of length $L = 3.5D$ and thickness $w = 0.2D$ attached to a fixed rigid cylinder of diameter $D$. (b) Representative vorticity field and corresponding plate deformation. (c) Temporal evolution of the horizontal and vertical tip displacements relative to the initial configuration. (d) Tip-oscillation amplitudes for bending orders from one to nine. Dashed lines indicate the reference amplitudes reported by (Turek and Hron, 2006).

The fluid has a density of $\rho_f = 1000\,\mathrm{kg\,m^{-3}}$ and a kinematic viscosity of $\nu_f = 10^{-3}\,\mathrm{m^2\,s^{-1}}$. A parabolic velocity profile is imposed at the inlet, with a mean velocity of $\overline{U} = 1\,\mathrm{m\,s^{-1}}$, giving a Reynolds number of $Re = \overline{U}D/\nu_f = 100$. No-slip conditions are imposed at the channel walls and cylinder surface, and a convective boundary condition is applied at the outlet. The fluid domain is discretized using a uniform Cartesian grid of $1024 \times 256$ cells, and the coupling time step is $\Delta t_c = 10^{-4}\,\mathrm{s}$. The plate has a density of $\rho_s = 10{,}000\,\mathrm{kg\,m^{-3}}$, a Young's modulus of $E = 1.4\,\mathrm{MPa}$, and a Poisson's ratio of 0.4. The stationary boundaries are represented using BDIM, while the plate is modeled using the planar GVS formulation and coupled to the fluid through VBM.

The system is simulated for 20 seconds until the plate develops sustained oscillations in the cylinder wake. Figure 3(b) shows a representative instantaneous vorticity field together with the deformed plate. Regions of opposite-signed vorticity develop around the cylinder and plate and are transported downstream, while the plate undergoes large transverse deformation. The corresponding tip-displacement histories are shown in Figure 3(c). Following an initial transient, the oscillations grow and reach an approximately periodic response by $t \approx 13\,\mathrm{s}$. The vertical displacement dominates the motion, while the horizontal displacement oscillates about a negative mean as the plate bends. To examine the influence of the reduced structural representation, the polynomial order of the GVS bending-strain basis is varied from one to nine. Figure 3(d) compares the horizontal and vertical tip-oscillation amplitudes with the reference values of (Turek and Hron, 2006). Here, amplitude denotes half the peak-to-peak displacement in the established oscillatory regime. The first-order approximation underpredicts both amplitudes, whereas the second-order approximation overpredicts them. Further enrichment reduces the dependence of the response on bending order, with only small changes beyond third order.

At ninth order, the horizontal and vertical amplitudes are 0.01236 m and 0.08240 m, respectively, compared with reference values of 0.01244 m and 0.08060 m. These correspond to relative differences of approximately 0.66% and 2.23%. The results demonstrate convergence of the tip-oscillation amplitudes with enrichment of the bending-strain basis and close agreement with the reference amplitudes. This benchmark therefore supports the ability of the coupled GVS–fluid formulation to reproduce the large-amplitude planar response of an elastic plate interacting with the wake of a stationary rigid body.

## 3.2. Three-Dimensional Vertical Rod

We next assess the three-dimensional coupling using an elastic rod suspended under gravity and subjected to cross-flow. This case evaluates the deformation produced by the combined action of hydrodynamic loading, gravity, and elastic restoring forces. The predicted rod inclination is compared with the empirical correlation and experimental measurements of Silva-Leon, Cioncolini and Filippone (2018), using the benchmark configuration considered by Tekinalp et al. (2025).

Figure 4(a) illustrates the configuration. A rod of length $L = 0.3\,\mathrm{m}$ and circular cross-section of diameter $D = L/11$ is clamped at its upper end and initially aligned with the negative $z$ direction. A uniform inlet velocity $v_{inlet}$ is imposed along the positive $x$ direction, while gravity acts vertically downward. Free-slip conditions are applied at the transverse domain boundaries, and a convective condition is imposed at the outlet. The computational domain has dimensions $1.8L \times 0.45L \times 1.8L$ in the $x$, $y$, and $z$ directions, respectively, and is discretized using a uniform Cartesian grid of $256 \times 64 \times 256$ cells. The coupling time step is $\Delta t_c = 10^{-4}\,\mathrm{s}$, and the simulations are advanced to $t_f = 15\,\mathrm{s}$ to capture the transient reconfiguration and subsequent nearly stationary response. The rod has a solid density of $\rho_s = 1000\,\mathrm{kg\,m^{-3}}$, a bending modulus of $E_b = 1264.2\,\mathrm{Pa}$, an axial modulus of $E_a = 4.0812 \times 10^4\,\mathrm{Pa}$, and a shear modulus of $G = 1251.68\,\mathrm{Pa}$. These define the bending, axial, shear, and torsional rigidities as $E_b I$, $E_a A$, $GA$, and $GJ$, respectively, where $A = \pi D^2/4$, $I = \pi D^4/64$, and $J = 2I$. The axial modulus is selected such that $E_a A L^2/(E_b I) = 62500$. Third-order Legendre bases represent bending and torsion, while first-order bases represent extension and shear, giving 18 generalized coordinates. Structural viscous damping is included using the coefficient $\eta = 10^4\,\mathrm{Pa\,s}$ in the constitutive formulation. The lateral surface is sampled at 72 axial stations with 15 angular marker positions per ring, including the repeated circumferential endpoint, and additional concentric rings close both ends. Interaction with the fluid is imposed through VBM using feedback coefficients $\alpha = 3.18 \times 10^5\,\mathrm{N\,m^{-3}}$ and $\beta = 63.8\,\mathrm{N\,s\,m^{-3}}$, with surface-area quadrature weights converting the feedback traction into marker forces.

The computational realization uses a fluid density of $\rho_f = 1.2100\,\mathrm{kg\,m^{-3}}$, corresponding to a solid-to-fluid density ratio of $\rho_s/\rho_f = 826.45$, and a kinematic viscosity of $\nu_f = 1.0452 \times 10^{-3}\,\mathrm{m^2\,s^{-1}}$. The response is characterized by the Reynolds number,

$$Re = \frac{v_{inlet} D}{\nu_f}, \tag{35}$$

which is varied by changing the inlet velocity while holding the fluid properties, gravity, geometry, and structural properties fixed. Eight cases are considered over $25 \leq Re \leq 200$ in increments of 25, corresponding to inlet velocities from approximately 0.9581 to $7.6647\,\mathrm{m\,s^{-1}}$. The gravitational acceleration is set to $g = 0.14809\,\mathrm{m\,s^{-2}}$, satisfying the benchmark scaling $gD/v_{inlet}^2 = 2.75/Re^2$ used by Tekinalp et al. (2025).

The deformation is characterized by the inclination angle $\theta$ of the clamped-end-to-tip chord projected onto the $x$–$z$ plane, measured relative to the inlet-flow direction. Thus, the initially vertical rod has $\theta = 90°$, while decreasing inclination indicates increasing alignment with the flow. The inclination reported for each case is the recorded value at $t = 15\,\mathrm{s}$, consistent with the end of the displayed histories. The late-time histories are also examined to distinguish a nearly stationary response from residual oscillations.

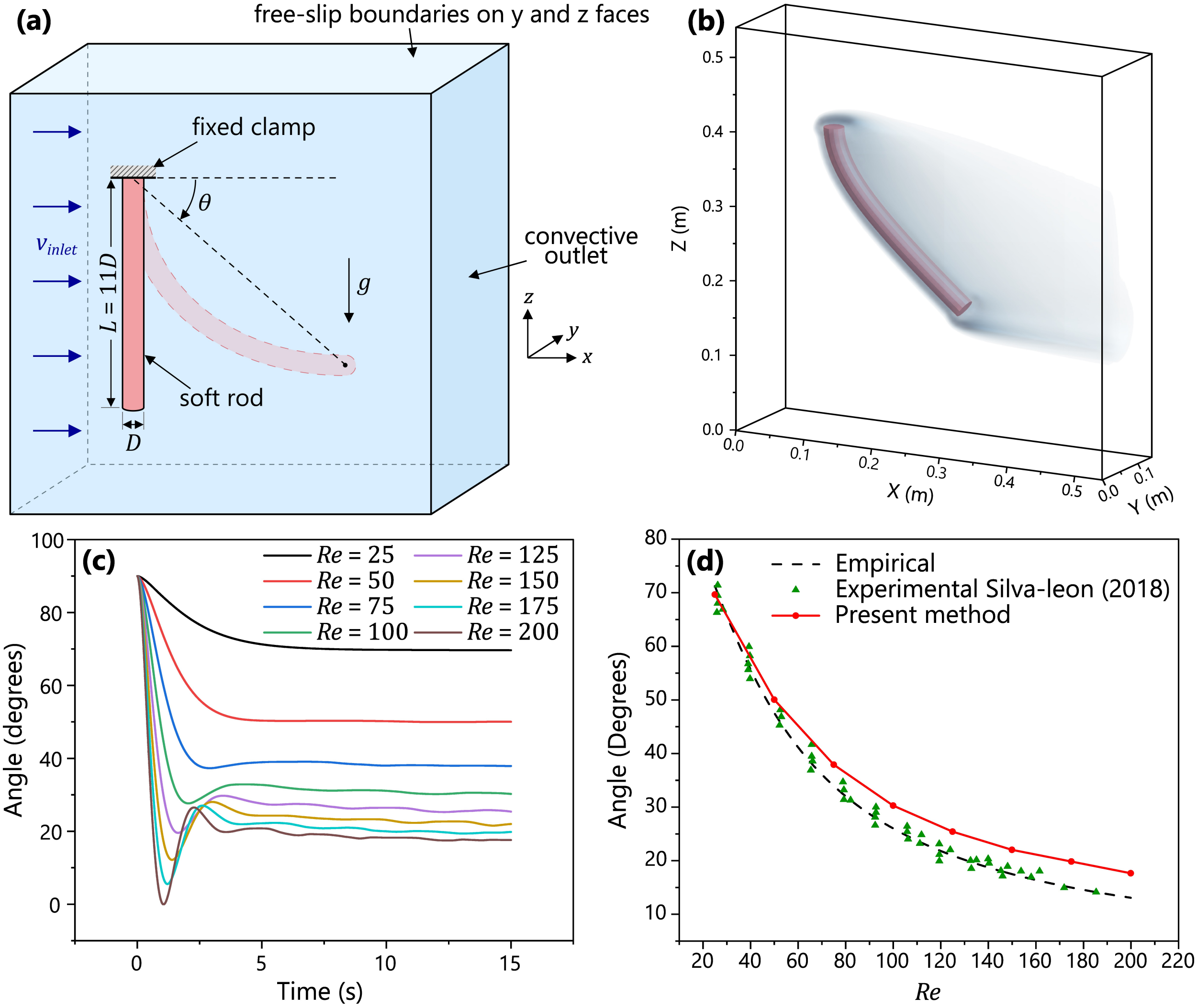

**Figure 4:** Three-dimensional elastic rod subjected to cross-flow and gravity, simulated on a $256 \times 64 \times 256$ grid. (a) Configuration and boundary conditions, showing the initially vertical rod, its deformed configuration, and the inclination angle $\theta$ measured relative to the inlet-flow direction. (b) Representative deformed rod and surrounding flow visualization. (c) Temporal evolution of the inclination angle for Reynolds numbers from 25 to 200. (d) Comparison of the final simulated inclinations at $t = 15\,\mathrm{s}$ with the empirical prediction and experimental measurements of Silva-Leon et al. (2018).

Figure 4(b) shows a representative deformed configuration and the surrounding flow. The rod bends downstream under hydrodynamic loading, while its weight and internal elastic stresses oppose this reconfiguration. The angle histories in Figure 4(c) show a monotonic approach to a nearly stationary response at the lowest Reynolds number, whereas higher Reynolds numbers produce a faster initial deflection followed by an overshoot and damped oscillations. Small residual variations remain in some of the higher-Reynolds-number cases near the end of the displayed interval. Figure 4(d) compares the inclinations at $t = 15\,\mathrm{s}$ with the empirical prediction and experimental measurements. The simulated angle decreases from approximately $70°$ at $Re = 25$ to approximately $18°$ at $Re = 200$, reproducing the progressive alignment of the rod with the flow. The predictions follow the overall experimental trend, with closer agreement at lower Reynolds numbers and a tendency to overpredict the inclination at higher Reynolds numbers. The latter corresponds to slightly less downstream alignment than indicated by the empirical correlation. The experimental points also exhibit scatter, providing context for the differences between individual measurements, the empirical curve, and the numerical predictions.

**Table 2**
Computational parameters for the two- and three-dimensional fish-swimming cases. Grid dimensions exclude ghost cells and are ordered as $(x, y)$ and $(x, y, z)$, respectively. Angular sampling in the spatial case includes the repeated circumferential endpoint.

| Parameter | 2D | 3D |
| --- | --- | --- |
| Domain dimensions | $7L \times 1.421875L$ | $4L \times 2L \times 0.5L$ |
| Fluid grid | $3072 \times 624$ | $640 \times 320 \times 80$ |
| Initial head position | $(5.45L, 0.7109375L)$ | $(2.9L, L, 0.25L)$ |
| Final time | $10T$ | $6T$ |
| Coupling time step | $10^{-4}\,\mathrm{s}$ | $10^{-4}\,\mathrm{s}$ |
| Solid and fluid densities | $1\,\mathrm{kg\,m^{-3}}$ | $1\,\mathrm{kg\,m^{-3}}$ |
| Young's modulus | 22500 Pa | 22500 Pa |
| Effective shear modulus | 7500 Pa | 7500 Pa |
| Generalized coordinates | 14 | 29 |
| Integral feedback coefficient $\alpha$ | $8.0 \times 10^{4}\,\mathrm{N\,m^{-3}}$ | $3.2 \times 10^{4}\,\mathrm{N\,m^{-3}}$ |
| Proportional feedback coefficient $\beta$ | $10\,\mathrm{N\,s\,m^{-3}}$ | $32\,\mathrm{N\,s\,m^{-3}}$ |

This comparison supports the ability of SoRoLily to reproduce the large reconfiguration of an elastic body under combined fluid loading and gravity. Together with the preceding two-dimensional benchmark, it assesses the coupled formulation through both sustained oscillations and a predominantly steady deformation, with the rod case additionally evaluating three-dimensional fluid loading around a finite circular cross-section.

### 3.3. Two- and Three-Dimensional Anguilliform Swimmers

The assessment is extended to active locomotion through two- and three-dimensional simulations of an anguilliform swimmer. Unlike the preceding configurations, the fish is not attached to a fixed support, and its translation and rotation evolve together with its deformation and the surrounding flow. The geometry and virtual-body actuation follow the swimming cases of Tekinalp et al. (2025), which include comparisons with the results of Kern and Koumoutsakos (2006). These cases examine the ability of the reduced structural formulation to reproduce load-driven swimming, including the development of forward velocity, lateral oscillations, and the associated wake.

The fish has length $L = 1\,\mathrm{m}$ and is initially straight and at rest in fluid. Its longitudinal axis initially points from head to tail along the positive $x$ direction, so forward swimming occurs predominantly towards negative $x$, as illustrated in Figure 5(a). The planar model has a rounded head and a tapered outline, while the spatial model uses elliptical cross-sections with longitudinally varying half-width and half-height. The two configurations therefore differ in their structural geometry as well as the dimensionality of the surrounding flow. Both models neglect gravity and use impermeable free-slip conditions at the outer boundaries, with no imposed inlet flow or prescribed swimming velocity. The computational parameters are summarized in Table 2. Both cases use the density-normalized parameterization of the reference implementation, with equal solid and fluid densities and an actuation period of $T = 1\,\mathrm{s}$. The kinematic viscosity is $\nu_f = 1.4 \times 10^{-4}\,\mathrm{m^2\,s^{-1}}$, giving an actuation-based Reynolds number $Re_T = L^2/(T\nu_f) \approx 7143$. Sixth-order Legendre bases represent bending, while first-order bases represent extension and shear. The three-dimensional model additionally includes a second-order torsional basis. Including the free-base coordinates, the planar and spatial models contain 14 and 29 generalized coordinates, respectively.

Actuation is generated using a virtual fish whose target transverse displacement is

$$y_{\mathrm{v}}(s, t) = 0.125L\,\mathcal{R}(t)\frac{0.03125 + s/L}{1.03125}\sin\left(\frac{2\pi s}{L} - \frac{2\pi t}{T}\right), \tag{36}$$

where $s \in [0, L]$ is the material coordinate. The ramp function is $\mathcal{R}(t) = [1 - \cos(\pi t/T)]/2$ for $0 \leq t \leq T$ and $\mathcal{R}(t) = 1$ thereafter, introducing the actuation gradually over the first period. The displacement amplitude increases towards the tail, producing a traveling wave along the body. Swimming velocities are calculated from the centre-of-mass motion. For comparison with the reference results, the laboratory-frame velocity is resolved relative to a fixed mean swimming direction obtained from the cycle-averaged displacement, excluding the initial actuation period. The parallel component $V_{\parallel}$ is the projection onto this direction. Following the reference post-processing convention, the signed perpendicular diagnostic $V_{\perp}$ is calculated by summing the residual Cartesian velocity components after removal of the parallel projection. In three dimensions, this signed quantity is distinct from the magnitude of the transverse velocity. Time and velocity are normalized by $T$ and $L/T$, respectively; since $L = 1\,\mathrm{m}$ and $T = 1\,\mathrm{s}$, their numerical values coincide with the dimensional quantities displayed in Figure 5.

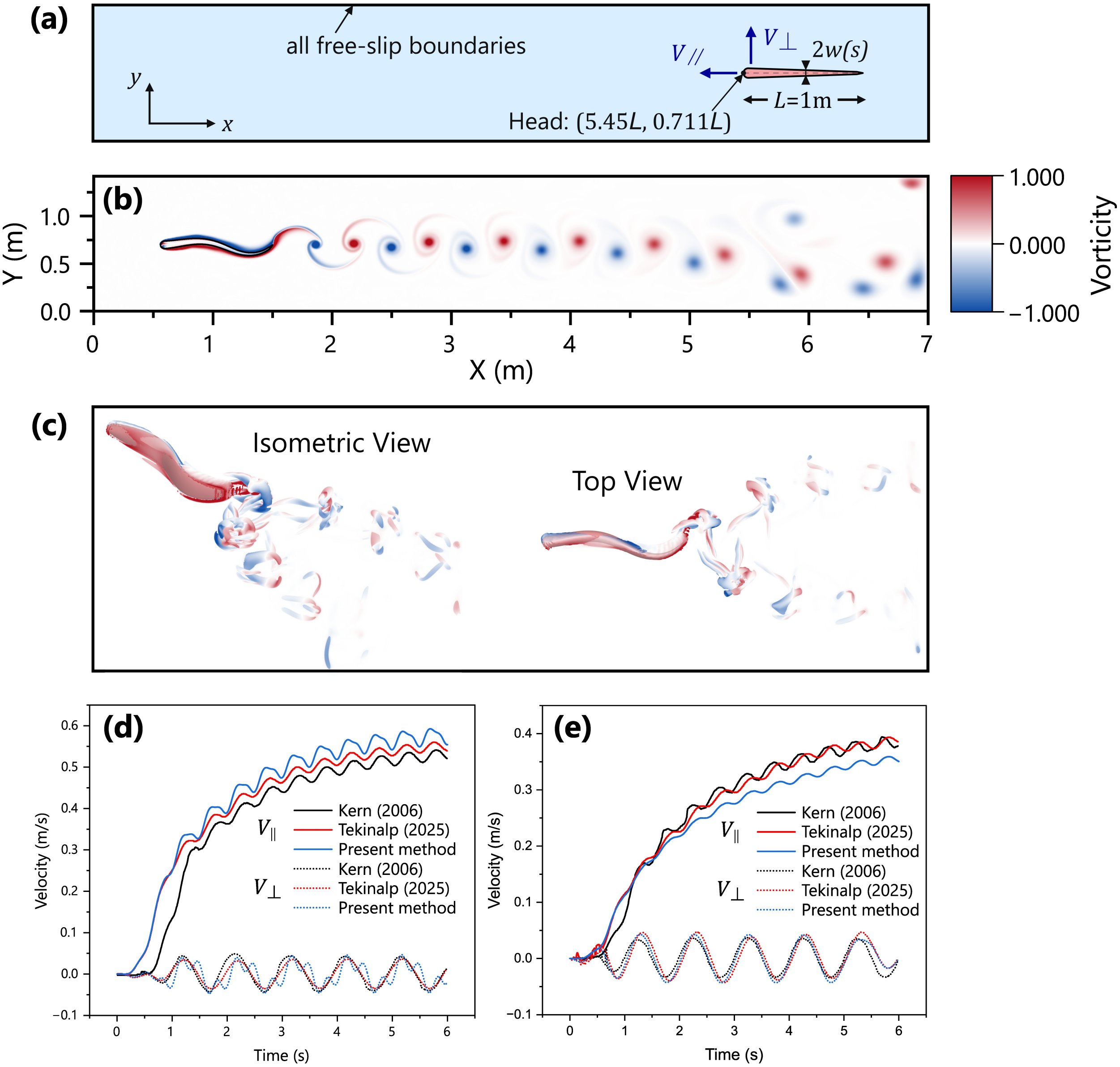

**Figure 5:** Two- and three-dimensional anguilliform swimming. (a) Planar configuration, initial head position, and free-slip outer boundaries. (b) Two-dimensional fish configuration and signed vorticity field at $t = 10T$. (c) Three-dimensional wake at $t = 6T$, shown in isometric and top views using a $Q$-based visualization colored by the spanwise vorticity component. (d,e) Parallel and signed perpendicular centre-of-mass velocities for the two- and three-dimensional cases, respectively, compared with digitized reference curves from Kern and Koumoutsakos (2006) and Tekinalp et al. (2025). Solid lines denote $V_\parallel$ and dotted lines denote $V_\perp$.

Figure 5(b) shows alternating regions of positive and negative vorticity developing along the undulating body and being shed into its wake. The fish translates away from its initial position while leaving a sequence of vortical structures behind it. The three-dimensional views in Figure 5(c) reveal a spatial wake extending beyond the plane of the imposed target undulation. These visualizations demonstrate the simultaneous evolution of body deformation, translation, and the surrounding flow, while the quantitative comparison below concerns the swimming velocities. Figures 5(d) and (e) show the initial acceleration and subsequent oscillatory swimming response. Over the final complete period displayed, $5T \leq t \leq 6T$, the mean forward velocities are approximately $0.572\ L/T$ and $0.349\ L/T$ in two and three dimensions, respectively. The corresponding amplitudes of the signed perpendicular diagnostic, defined as half its peak-to-peak variation over the same interval, are approximately $0.046\ L/T$ and $0.025\ L/T$. Because the forward velocity continues to evolve, these values characterize the final displayed cycle rather than an established steady swimming speed.

For quantitative comparison, the mean forward velocities are evaluated over the common interval $5 \leq t/T \leq 5.97$. In two dimensions, the predicted mean velocity exceeds the results of Tekinalp et al. (2025) and Kern and Koumoutsakos (2006) by approximately 5% and 9%, respectively. In three dimensions, it is approximately 8% lower than both reference results. The simulations reproduce the development of forward motion and the periodic lateral response, while retaining differences in propulsion velocity. The lower forward velocity in the spatial case is consistent with the ordering of the reference results, although differences between the planar and spatial body geometries prevent attributing this change solely to flow dimensionality.

These cases extend the assessment of SoRoLily from supported passive structures to actively driven, freely moving bodies. The comparisons demonstrate load-driven swimming using a finite set of strain coordinates coupled to resolved flow, while identifying discrepancies that require further investigation. The present calculations use finite free-slip domains, whereas SOPHT employs an unbounded-flow formulation, and the generalized damping applied here differs from its rod-based damping treatment. These differences, together with the structural and interface discretizations, remain possible contributors to the velocity discrepancies; their individual effects cannot be established from the present comparisons alone.

# 4. Flagellar Propulsion

The framework is next applied to flagellar propulsion driven by rotary actuation. The assessment begins with a single flexible flagellum, examining compliance-dependent loading and comparing predicted spatial deformation with experimental measurements. It then extends to a branched three-flagella robot that combines rigid components, multiple deformable links, prescribed shaft rotation, and load-driven axial translation.

## 4.1. Single Rotating Flagellum

### *4.1.1. Numerical Model and Compliance Study*

The single-flagellum configuration consists of a tapered flexible filament driven by a fixed motor in initially static water. This configuration is used to examine rotary actuation, compliance-dependent propulsion, and experimentally measured spatial deformation. Unlike the preceding benchmarks, this configuration involves prescribed rotation at the base and large spatial deformation of the compliant body. To recover the loads transmitted to the support, Eq. (16) is augmented with holonomic constraints representing the fixed support and prescribed motor rotation:

$$
\begin{aligned}
M(\mathbf{q})\ddot{\mathbf{q}} + C(\mathbf{q}, \dot{\mathbf{q}})\dot{\mathbf{q}} + D\dot{\mathbf{q}} + K\mathbf{q} &= \boldsymbol{\tau}_{\mathrm{a}} + \boldsymbol{\tau}_{\mathrm{ext}} + A(\mathbf{q}, t)^{\top}\boldsymbol{\lambda}, \\
\mathbf{h}(\mathbf{q}, t) &= \mathbf{0}, \qquad A = \frac{\partial \mathbf{h}}{\partial \mathbf{q}}.
\end{aligned}
\tag{37}
$$

Here, $\mathbf{h}$ contains the holonomic constraint equations, $A$ is their Jacobian, and $\boldsymbol{\lambda}$ contains the Lagrange multipliers defining the generalized constraint reactions $A^{\top}\boldsymbol{\lambda}$ exerted on the assembly. The coordinate vector includes the constrained support and joint coordinates before their elimination from the time-integration system. Efforts associated with prescribed joint motions are recovered through the constraint reactions and are not counted again in $\boldsymbol{\tau}_{\mathrm{a}}$. The corresponding constraint reactions determine the forces and moments required to maintain the imposed motion. If $\mathbf{F}_{\mathrm{s}\to\mathrm{b}}$ denotes the force exerted by the support on the assembly, expressed in the global frame, the axial thrust transmitted to the support is

$$
F_{\mathrm{ax}}(t) = -\mathbf{e}_{\mathrm{ax}}^{\top}\mathbf{F}_{\mathrm{s}\to\mathrm{b}}(t), \tag{38}
$$

where $\mathbf{e}_{\mathrm{ax}}$ is the fixed unit vector along the motor axis in the chosen positive-thrust direction. The minus sign accounts for the equal-and-opposite force exerted by the assembly on the support.

Figure 6(a) illustrates the computational configuration. The assembly consists of a curved hook connected to a flexible flagellum of length $L = 0.30\,\mathrm{m}$. The hook has a length of $0.05\,\mathrm{m}$, a constant radius of $0.0125\,\mathrm{m}$, and a reference bend angle of 45°, providing an initial offset of the flagellum from the motor axis. The hook retains its reference shape during rotation, while the flagellum is free to deform. The flagellum has a circular cross-section whose radius decreases linearly along its length,

$$r(X) = r_{\text{base}} + \left(r_{\text{tip}} - r_{\text{base}}\right) \frac{X}{L}, \qquad 0 \leq X \leq L, \tag{39}$$

where $r_{\text{base}} = 0.0125\,\text{m}$ and $r_{\text{tip}} = 0.001\,\text{m}$.

The motor position and axis are fixed, and its angular displacement is prescribed as

$$\varphi(t) = \omega t, \qquad \omega = -\frac{2\pi n}{60}, \tag{40}$$

where $n$ is the rotational speed in revolutions per minute. The sign specifies the imposed rotation direction in the model coordinate system. The flexible flagellum is represented using the three-dimensional GVS formulation, with third-order Legendre polynomial bases for bending and torsional strains and linear bases for axial and shear strains. This gives 18 unknown structural coordinates, while the support configuration and motor rotation are prescribed. The solid density is $\rho_s = 1000\,\text{kg}\,\text{m}^{-3}$, and the Poisson's ratio is 0.5. Viscous material damping is included, and gravity is neglected in this configuration because its effect on the flagellum shape is expected to be negligible.

The surrounding water is modeled with a density of $\rho_f = 1000\,\text{kg}\,\text{m}^{-3}$ and a kinematic viscosity of $\nu_f = 10^{-6}\,\text{m}^2\,\text{s}^{-1}$. The computational domain measures $1.0 \times 1.0 \times 0.8\,\text{m}$ and is discretized using a uniform Cartesian grid of $160 \times 160 \times 128$ cells, giving a spacing of $\Delta x = 6.25\,\text{mm}$. The motor pivot is located at $(0.5, 0.5, 0.65)\,\text{m}$ in the fluid domain. Free-slip conditions are applied at all external faces, and no background flow is imposed. The fluid motion therefore develops in response to the rotating assembly. Figure 6(b) provides a representative visualization of the resulting three-dimensional flow. The sensitivity of the tip-orbit radius to fluid-grid refinement is reported in Appendix A.

The fluid–structure interface is represented by 60 cross-sectional rings on each physical link, with 20 angular marker positions per ring. Fluid velocities are interpolated using component-specific four-point Peskin stencils, modified to select samples on the outward side of each marker. The interpolation weights are normalized and reused to spread the opposite interaction forces to the fluid. The feedback gains are $\alpha = 10^8\,\text{N}\,\text{m}^{-3}$ and $\beta = 2 \times 10^4\,\text{N}\,\text{s}\,\text{m}^{-3}$. The solid and fluid solvers exchange loads at a synchronization interval of $\Delta t_c = 10^{-5}\,\text{s}$. To assess the duration of the initial structural transient, the baseline flagellum is simulated at 60 rpm for six complete rotations, corresponding to 6 s. The backbone is sampled at 100 material locations along the flexible filament, and their Cartesian coordinates are recorded at 5° intervals of motor rotation. For each material location and rotational phase, a reference position is obtained by averaging the corresponding coordinates over rotations three to six. Each of the six rotations is then compared with this phase-matched mean, and the differences are summarized using a root-mean-square error over the sampled backbone coordinates and phases. Comparing configurations at equal motor phases separates changes between successive rotations from the periodic motion within each rotation.

Figure 6(c) shows that the largest difference occurs during the first rotation, with an RMSE of approximately 0.059 m. This decreases to approximately 0.010 m during the second rotation and 0.007 m during the third. The subsequent rotations retain differences of comparable magnitude, without a monotonic decrease. The substantial reduction after the initial rotations indicates that the principal startup deformation has subsided and that the third rotation provides a representative approximation of the later periodic structural response. Accordingly, the third rotation is selected as the evaluation window for the tip-orbit radius and axial thrust reported in Figures 6(d) and (e). At rotational speed $n$, this window corresponds to $2T \leq t \leq 3T$, where $T = 60/n$ is the rotation period. The repeatability assessment supports this choice for the baseline 60 rpm case, while the remaining differences quantify the residual cycle-to-cycle variation. To examine the influence of compliance, the numerical study considers rotational speeds from 30 to 60 rpm and Young's moduli from $10^4$ to $10^{10}$ Pa. Figures 6(d) and (e) show that stiffness affects both the swept geometry and the direction of the resulting axial thrust. At low moduli, substantial deformation reduces the tip-orbit radius, with higher rotational speeds generally producing greater reconfiguration. Increasing the modulus suppresses this deformation, and the orbit radius approaches its rigid-reference value. The thrust response, however, is nonmonotonic: positive thrust is obtained for compliant configurations, with the strongest positive response occurring at intermediate stiffness for the higher rotational speeds. Further increases in modulus reverse the thrust direction, producing negative values that approach the corresponding rigid-reference forces. Compliance therefore influences both the magnitude and the sign of the axial loading.

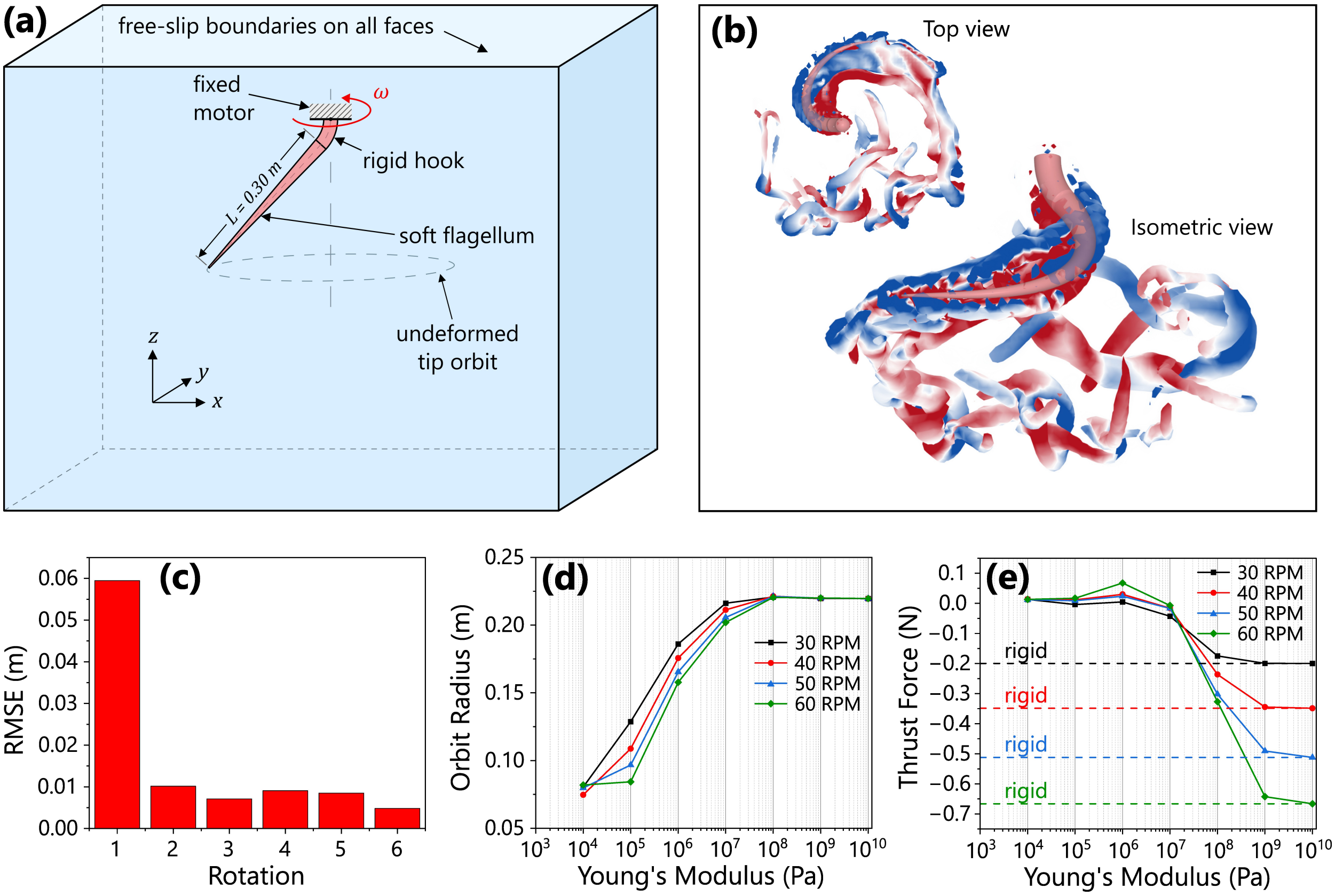

**Figure 6:** Numerical configuration, cycle-to-cycle repeatability, and stiffness-dependent response of the rotating flagellum. (a) Fixed motor, curved hook, and tapered flexible flagellum immersed in initially quiescent fluid, with free-slip conditions at the computational boundaries. The dashed orbit indicates the tip trajectory in the absence of deformation. (b) Representative flow structures surrounding the deformed flagellum, shown in top and isometric views. (c) Root-mean-square differences between the backbone coordinates in each rotation and the phase-matched mean coordinates from rotations three to six, evaluated at 100 material points and $5^\circ$ phase intervals for a six-second simulation at 60 rpm. (d) Tip-orbit radius as a function of Young's modulus for rotational speeds of 30, 40, 50, and 60 rpm. (e) Corresponding axial thrust, with dashed lines indicating the rigid-reference values. The radius and thrust results in panels (d) and (e) are evaluated over the third rotation.

This reversal is consistent with the experimental observations of Armanini et al. (2021), who reported pushing propulsion for flexible flagellar modules and pulling propulsion for a rigid counterpart. They attributed the difference to deformation of the flexible filament into a spatially curved configuration, which changes the local orientation of the body relative to the surrounding flow and consequently the axial contributions of the hydrodynamic forces. In the rigid limit, this deformation is suppressed and the loading is governed by the undeformed geometry and its inclination imposed by the hook. The present stiffness sweep connects these compliant and rigid regimes within a resolved-flow FSI model. The small thrust obtained for some highly compliant configurations further indicates that flexibility alone does not guarantee strong propulsion: excessive reconfiguration can substantially reduce the swept radius, whereas intermediate stiffness can retain sufficient motion while allowing deformation favorable to positive thrust. Conversely, the convergence of the orbit radii at high stiffness, despite increasingly negative thrust at higher rotational speeds, shows that tip-orbit radius alone is insufficient to characterize propulsive performance.

For comparison with the experiments, the generalized coordinates and velocities are retained to reconstruct the trajectories of material points along the flagellum. The model also records the three force and three moment components transmitted by the assembly to the fixed support, expressed in the global frame about the motor pivot. These support reactions include the modeled structural inertia and fluid loading and provide the numerical quantities for comparison with the measured forces and moments.

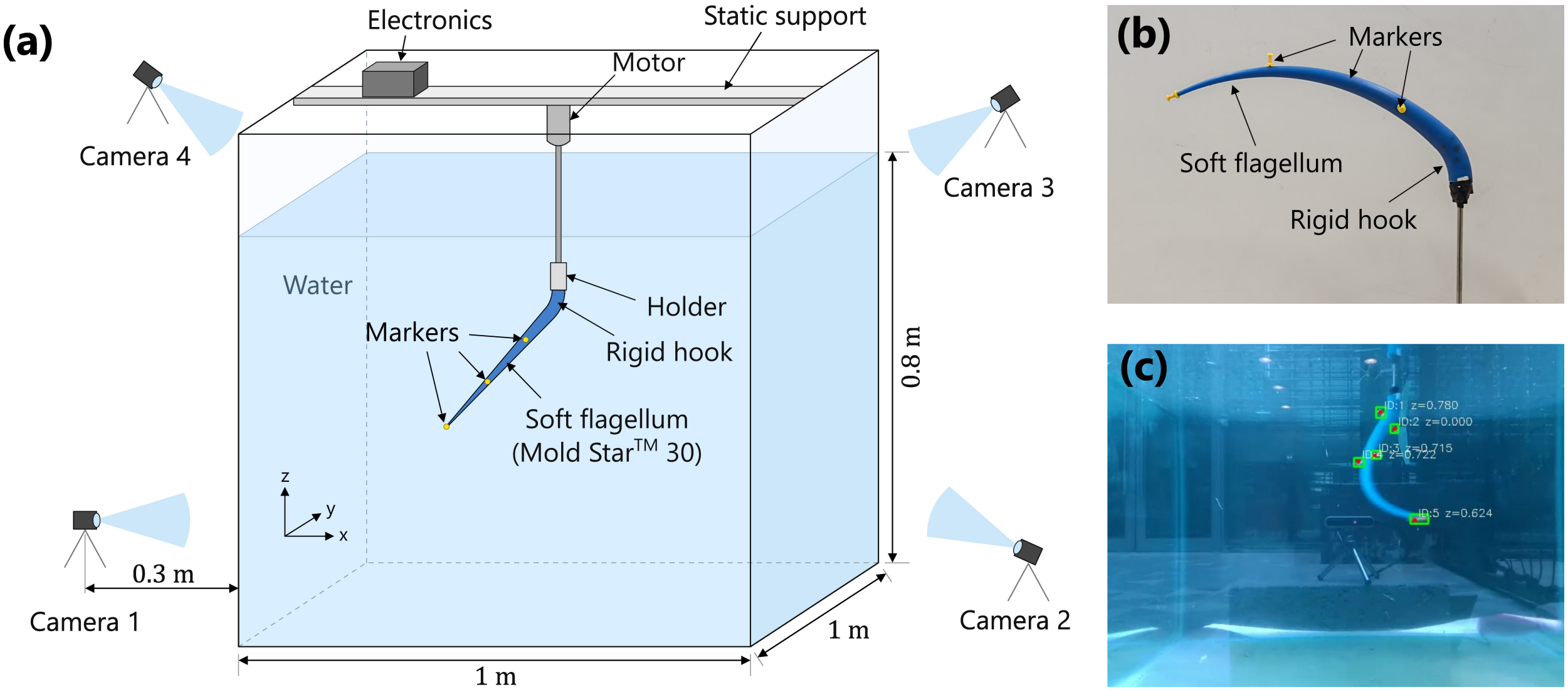

**Figure 7:** Experimental setup and marker tracking for the rotating Mold Star 30 flagellum. (a) Schematic of the motor-driven assembly and four-camera arrangement around a tank with a horizontal footprint of $1 \times 1\,\mathrm{m}$ and a water depth of approximately $0.8\,\mathrm{m}$. Four Intel RealSense D415 RGB-D cameras acquire images at $30\,\mathrm{frames\,s^{-1}}$. (b) Photograph of the fabricated soft flagellum, rigid hook, and attached surface markers. (c) Representative underwater image showing YOLOv8 marker detections, marker identifiers, and depth values obtained from the RGB-D camera.

### *4.1.2. Marker Tracking and Data Acquisition*

The experimental setup is illustrated in Figure 7(a). The flagellum is submerged in a water-filled tank with a horizontal dimension of $1 \times 1\,\mathrm{m}$ and a water depth of approximately $0.8\,\mathrm{m}$. A static support above the tank holds the motor, which drives the submerged flagellum through a shaft, holder, and rigid hook. The flexible filament is fabricated from Mold Star 30 silicone, with a Young's modulus of $E = 662\,\mathrm{kPa}$ and a density of $\rho_s = 1120\,\mathrm{kg\,m^{-3}}$. The motor position and rotation axis remain fixed, while the filament deforms in response to the imposed rotation and surrounding fluid. Figure 7(b) shows the fabricated flagellum, its rigid hook, and the surface markers used for tracking. Five markers are distributed along the assembly, with the first located near the hook–flagellum junction and the remaining markers positioned along the flexible segment towards its tip. Their circumferential orientations are 90°, 0°, 180°, 90°, and 0°, respectively. Four Intel RealSense D415 RGB-D cameras are positioned around the tank to observe the assembly from complementary viewpoints. Image sequences are acquired at $30\,\mathrm{frames\,s^{-1}}$, and YOLOv8 is used to detect and track the markers in the RGB images. Figure 7(c) shows a representative underwater image with the detected markers, their identifiers, and depth values obtained from the RGB-D camera. The marker image locations and associated depth measurements provide the observations used to recover the spatial configuration of the rotating assembly.

Optical measurements through the tank interfaces are affected by refraction, which alters the relationship between the observed image locations and the physical positions of submerged points. The reconstruction therefore incorporates refraction correction following the approach of Digumarti, Chaurasia, Taneja, Siegwart, Thomas and Beardsley (2016). The corrected measurements are used to recover three-dimensional marker positions for the observed flagellum configurations. Since the markers are attached to the surface, their positions are subsequently transformed to the corresponding backbone locations using their cross-sectional offsets. These backbone-corrected marker positions provide the experimental reference for comparison with the numerical centreline. A kinematics-based reconstruction using Eq. (11) is fitted to the experimental marker data to obtain a continuous representation of the flagellum shape (Alkayas, Mathew, Feliu-Talegon, Deng, Thuruthel and Renda, 2024). The corrected measurements and fitted reconstruction are retained separately, allowing reconstruction residuals to be distinguished from discrepancies in the coupled simulation.

For comparison with the numerical results, the simulated assembly is translated to the experimental pivot position, and the azimuth of the hook endpoint is used to match rotational phase. This registration uses the prescribed portion of the assembly without fitting the flexible-marker trajectories, so the remaining marker positions assess the predicted deformation at corresponding phases. Although the cameras acquire images at a known rate, the processed marker records used here do not retain acquisition timestamps. The comparison is therefore performed by rotational phase rather than by synchronized transient time.

#### *4.1.3. Comparison with Experimental Deformation*

The experimental assessment examines whether the coupled simulator predicts the distributed deformation of a rotating flagellum from its geometry, material properties, and imposed motor motion. Figure 8(a) establishes the experimental shape used for the comparison. The red points are the backbone-corrected experimental markers, while the black curves are continuous backbones obtained by kinematics-based reconstruction. The vertical $y$–$z$ projections describe the axial extent and lateral bending of the filament, whereas the horizontal $x$–$y$ projections reveal its circumferential sweep. In both views, the reconstructed backbones follow the measured marker locations and provide a continuous representation of the spatially curved configurations. The reconstruction is fitted to the experimental observations and the coupled simulation is evaluated separately against the marker positions, preserving their role as an independent reference for the predicted deformation.

The simulations use the experimental filament geometry and material properties, with $E = 662\,\mathrm{kPa}$ and $\rho_s = 1120\,\mathrm{kg\,m^{-3}}$. Only the motor rotation is prescribed; the flexible shape develops through the balance of structural inertia, elasticity, damping, and hydrodynamic loading. For each rotational speed, simulated states from the third rotation are compared with experimental configurations at the same hook angle. This corresponds to 4–6 seconds at 30 rpm, 3–4.5 seconds at 40 rpm, 2.4–3.6 seconds at 50 rpm, and 2–3 seconds at 60 rpm. The motor pivot and hook orientation define the spatial registration without fitting the flexible-marker positions. Matching the hook angle allows the structural response to be compared at corresponding actuation phases even though synchronized experimental timestamps are unavailable.

The superposed configurations at 60 rpm in Figure 8(b) show that the simulation captures the principal three-dimensional bending and circumferential sweep throughout the displayed rotation. Both the experimental and simulated filaments develop a curved distal segment that is displaced circumferentially relative to the hook, producing a spatially curved rotating shape. The six displayed hook angles, approximately $60°$ apart, demonstrate this correspondence at several orientations rather than at a single selected position. The agreement extends along the flexible segment and supports the ability of the coupled model to reproduce the overall deformation generated by rotary actuation. Local differences in radial reach and distal curvature remain visible and are quantified by the marker comparisons.

Figure 8(c) reports the three-dimensional distance between each predicted marker location and its experimental counterpart at the same hook angle. The experimental positions have been corrected for refraction and projected onto the backbone, and the simulated positions are evaluated at the corresponding material locations in the same registered frame which makes the plotted errors quantify the prediction of the coupled dynamics. Marker 1, near the hook–filament junction, provides a check on the prescribed geometry and registration and markers 2–5 progressively assess deformation along the flexible body.

Across all four rotational speeds, the maximum errors of markers 2 and 3 are approximately 0.0039 m and 0.0177 m, respectively. The largest differences generally occur towards the tip, where the position reflects the accumulated effect of deformation along the filament. At 30 rpm, the tip-marker error ranges from approximately 0.052 to 0.074 m. The maximum tip-marker errors at 40, 50, and 60 rpm are approximately 0.039, 0.039, and 0.037 m, respectively. The distal differences should be interpreted alongside the spatial resolution of the fluid model. The 6.25 mm grid spacing exceeds the 2 mm tip diameter, which spans only approximately 0.32 fluid cells. The near-tip velocity gradients and hydrodynamic loading are consequently represented at a limited resolution, providing a plausible contribution to the local discrepancies. This does not prevent the coupled simulation from reproducing the main bending pattern and overall rotating geometry, which depend on the distributed interaction along the complete filament. The fluid-grid study in Appendix A further demonstrates that the mean tip-orbit prediction approaches the finest-grid result under refinement, supporting systematic assessment of this resolution effect. Quantifying its contribution to individual marker errors would require repeating the phase-matched comparison on finer grids.

The spatial overlays and marker errors support the use of SoRoLily for predicting the principal deformation of an actuated flexible filament in water. The main features of the experimentally observed shape are reproduced without imposing a target backbone or fitting the flexible-marker trajectories, providing evidence for the combined structural and fluid-coupling formulation. The comparison across several rotational speeds, material locations, and hook angles demonstrates that the agreement extends beyond a single configuration or scalar response. It connects the predicted distributed deformation to the measured motion of the physical filament while identifying the distal region as the main opportunity for improved local resolution.

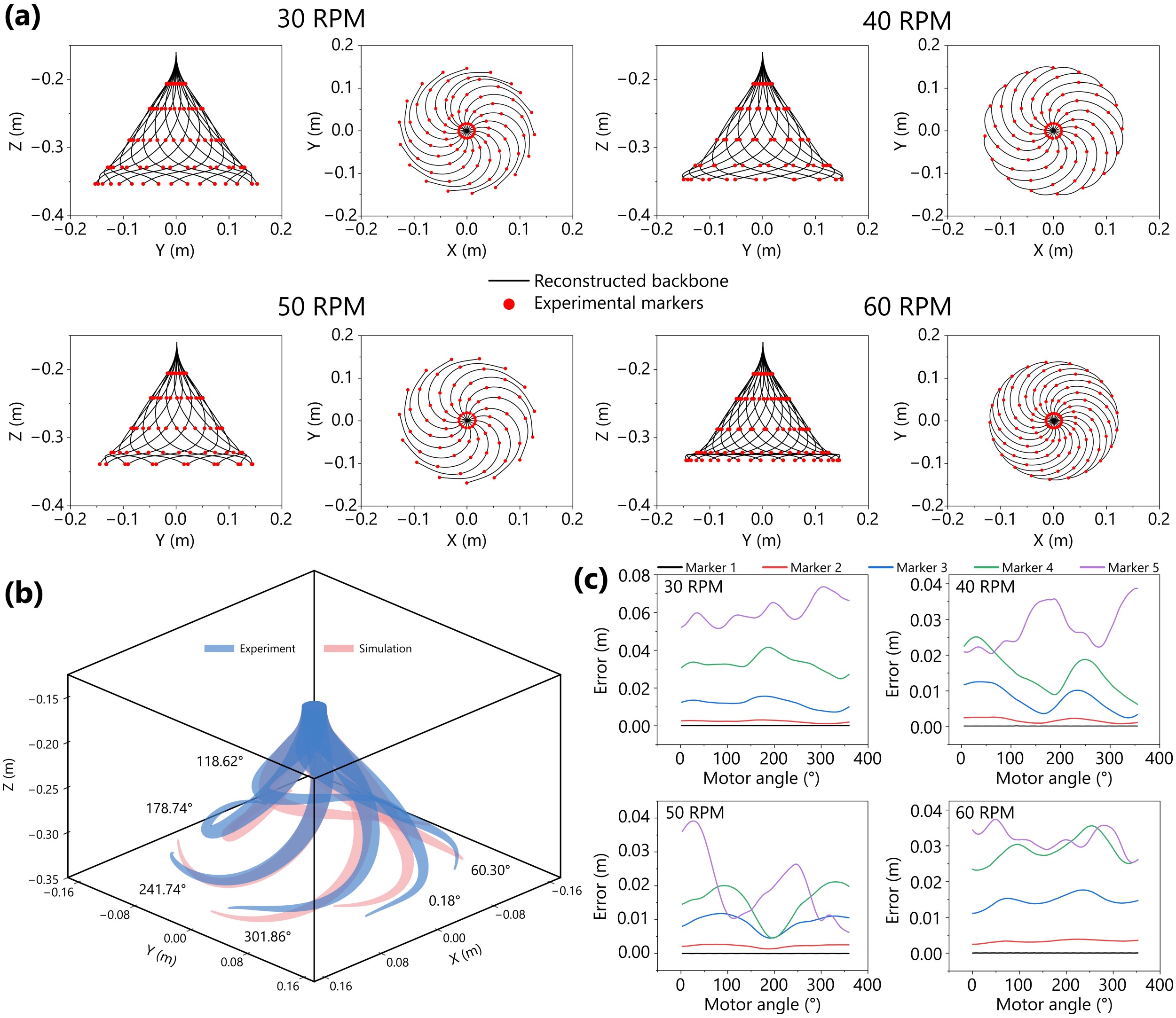

**Figure 8:** Experimental reconstruction and phase-matched assessment of the single rotating flagellum. (a) Backbone-corrected experimental marker positions (red) and kinematically reconstructed backbones (black) at 30, 40, 50, and 60 rpm, shown in vertical and horizontal projections. (b) Superposition of the experimentally reconstructed flagellum (blue) and coupled simulation prediction (pink) at six measured hook angles at 60 rpm. (c) Three-dimensional position errors for markers 1–5 as functions of motor angle at each rotational speed. Simulated states are taken from the third rotation and matched to the experimental configurations by hook angle.

## 4.2. Branched Three-Flagella Swimmer

Building on the single-flagellum assessment in Section 4.1, the final application considers a branched underwater robot combining rigid components and three rotating flexible flagella, based on the design of AlShehhi et al. (2024). This final case couples the deformation of three soft branches to rigid-body translation and prescribed joint rotation. Figure 9(a) shows the initial and deformed configurations. The body orientation and transverse position are constrained, while translation along the global $x$ axis remains free, approximating the straight-line guidance provided by the experimental floating system. The swimming velocity is therefore an output of the coupled dynamics rather than a prescribed input.

#### *4.2.1. Configuration and Numerical Setup*

The rigid body comprises two coaxial cylinders: a 0.25 m-long cylinder of diameter 0.15 m and a 0.15 m-long cylinder of diameter 0.08 m, giving a total body length of 0.40 m. A shaft of length 0.025 m and diameter 0.010 m connects the body to three rigid curved hooks arranged at 120° intervals about the shaft axis. Each hook has an arc length of 0.050 m, a circular cross-section of radius 0.0125 m, and a bend angle of approximately 42.3°. Each attached flexible flagellum is 0.70 m long, with its circular cross-section tapering linearly from a base radius of 0.0125 m to a tip radius of 0.00565 m. The two cylinders are represented as one rigid link, producing an eight-link model consisting of the body, shaft, three hooks, and three flexible filaments.

The filaments have Young's modulus $E = 0.6619\,\mathrm{MPa}$, density $\rho_s = 1120\,\mathrm{kg\,m^{-3}}$, Poisson's ratio 0.5, and material viscosity $\eta = 10^4\,\mathrm{Pa\,s}$. Fourth-order shifted Legendre bases describe torsion and bending about both transverse axes, giving 15 strain coordinates per filament; extension and shear are suppressed. Together with one axial translation coordinate and one prescribed motor angle, the model contains 47 generalized coordinates, of which 46 are dynamically determined. The motor rotates the shaft and attached branches at 60 rpm, corresponding to $2\pi\,\mathrm{rad\,s^{-1}}$, from the start of the simulation. The filaments are initially unstrained, the translational velocity is zero, and the water is initially at rest. Gravity and buoyancy are omitted in this configuration.

The fluid domain spans $x \in [-1.5, 1.5]\,\mathrm{m}$ and $y, z \in [-0.7, 0.7]\,\mathrm{m}$, with free-slip conditions on all outer faces. Water has density $\rho_f = 1000\,\mathrm{kg\,m^{-3}}$ and kinematic viscosity $\nu_f = 10^{-6}\,\mathrm{m^2\,s^{-1}}$. A uniform $720 \times 336 \times 336$ grid gives a spacing of approximately 4.17 mm, and the coupling interval is $\Delta t_c = 10^{-5}\,\mathrm{s}$. The feedback coefficients are $\alpha = 10^8\,\mathrm{N\,m^{-3}}$ and $\beta = 2 \times 10^4\,\mathrm{N\,s\,m^{-3}}$. Surface sampling is selected separately from the strain basis. The simulation is advanced for 20 s on the Madar high-performance computing system using an NVIDIA H200 GPU for fluid computation and the CPU for structural dynamics.

#### *4.2.2. Swimming Response and Experimental Comparison*

The branched swimmer brings together the capabilities examined in the preceding cases of having rotary actuation of compliant filaments, spatial deformation of several connected soft links, hydrodynamic loading of rigid components, and translation determined by the coupled dynamics. The prescribed input is the shaft rotation at 60 rpm; the swimming displacement, velocity, and filament configurations evolve as outputs. The results therefore assess the complete chain from motor motion to deformation, flow generation, and locomotion in a single branched rigid–soft system.

Figure 9(a) illustrates the change from the initially extended flagella to a more compact, spatially curved configuration during swimming. The surrounding flow in Figure 9(b), shown in isometric and front views, develops around the rotating branches and extends into their wake. The views illustrate the simultaneous representation of the deformed propulsive surfaces and the three-dimensional flow produced by the assembly. Each branch exchanges motion and forces with the same fluid domain, allowing the framework to account for their hydrodynamic interaction as well as the loading of the rigid body.

The axial displacement in Figure 9(c) reaches approximately 1.33 m after 20 s, equivalent to about 3.3 rigid-body lengths. The initial response includes a short backward motion before sustained forward translation develops. The velocity history in Figure 9(d) reaches a minimum of approximately $-0.017\,\mathrm{m\,s^{-1}}$ near $t = 0.33\,\mathrm{s}$ and subsequently becomes positive as the assembly accelerates. Over the later part of the simulation, forward motion persists with smaller velocity fluctuations than those associated with the initial acceleration.

For a quantitative comparison, the mean axial velocity over $15 \leq t \leq 20\,\mathrm{s}$ is approximately $0.0867\,\mathrm{m\,s^{-1}}$. Using the 0.40 m rigid-body length, this corresponds to approximately 13.0 body lengths per minute. At the same motor speed, AlShehhi et al. (2024) report an experimental swimming speed of 13 body lengths per minute, also equivalent to approximately $0.0867\,\mathrm{m\,s^{-1}}$. This agreement supports the predictive capability of the coupled framework because the numerical translation emerges from the fluid–structure interaction, with no imposed forward velocity. During this interval, the instantaneous simulated velocity ranges from approximately 0.082 to $0.093\,\mathrm{m\,s^{-1}}$, reflecting fluctuations about the mean forward motion. The predicted mean thus agrees with the experimental propulsion speed at the precision reported in the reference study.

The tip-radius histories in Figure 9(e) describe the compliant reconfiguration accompanying locomotion. The radius is measured from each flagellum centreline tip to the shaft axis, so it is unaffected by axial translation of the assembly.

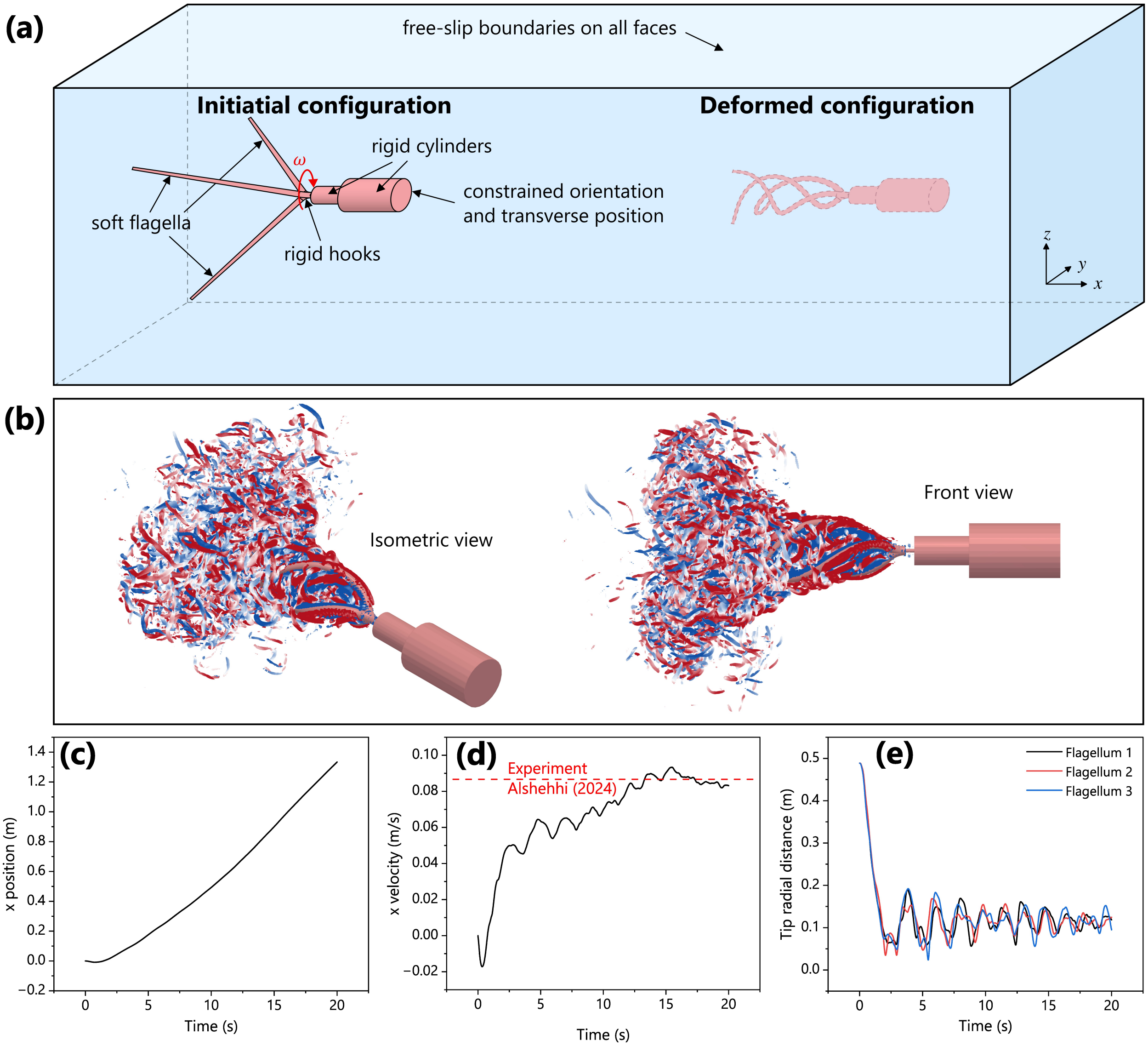

**Figure 9:** Three-dimensional locomotion of the branched three-flagella robot at 60 rpm. (a) Initial and deformed configurations, showing the rigid body, rotating hooks, flexible flagella, and constrained transverse position and body orientation. Axial translation remains free. (b) Isometric and front views of the flow structures generated by the rotating assembly. (c) Axial displacement of the body from its initial position. (d) Axial swimming velocity; the dashed line denotes the experimental speed reported by AlShehhi et al. (2024). (e) Instantaneous radial distance of each flagellum tip from the shaft axis.

All three branches start at a radius of approximately 0.489 m and undergo a pronounced initial contraction of their swept envelope. Over the final five seconds, their mean radii are approximately 0.115, 0.111, and 0.114 m, corresponding to reductions of about 77% from the initial value. The similar mean radii indicate a comparable overall reconfiguration of the three nominally identical flagella, while their individual fluctuations show that the evolving branch shapes are retained separately. This substantial change in the propulsive geometry demonstrates the importance of calculating deformation together with the fluid response when evaluating the swimmer.

The close agreement in mean swimming speed is especially useful when considered alongside the predicted structural response. The model produces both a strongly reconfigured three-branch geometry and the experimentally reported level of forward propulsion from the same prescribed rotary input. The experimental floating system is represented through constraints on transverse position and body orientation, providing a direct approximation of its guidance function. The smallest filament diameter spans approximately 2.7 fluid cells, leaving scope for finer-grid assessment of local loading and swimming-speed sensitivity. At the present resolution, the experimentally comparable mean speed and simultaneous prediction of branch reconfiguration provide encouraging evidence for modelling the integrated locomotion of the assembly.

This final example extends the assessment from individual flexible bodies to a robot with rigid links, a prescribed revolute joint, three deformable branches, and load-driven prismatic motion. The 47-coordinate structural representation accommodates these components within the same generalized dynamics and interface-force mapping used in the preceding cases. The combined prediction of spatial reconfiguration, surrounding flow, and experimentally comparable swimming speed supports the applicability of SoRoLily to the analysis of branched underwater soft robotic systems.

## 5. Conclusions

This work presented SoRoLily, a two-way fluid–structure interaction framework for slender soft bodies undergoing large deformation in two and three dimensions. The framework couples a reduced-order strain-based structural model with the incompressible Navier–Stokes solver WaterLily, combining geometrically nonlinear structural dynamics with surrounding-flow computation on CPUs or GPUs. Structural motion and distributed fluid forces are exchanged through a coupling formulation that allows interface sampling to be refined independently of the strain basis. The assessment progressed from passive-deformation and free-swimming benchmarks to an experimental comparison capturing the principal three-dimensional deformation of a rotating flagellum. The final branched three-flagella swimmer demonstrated the integration of rigid components, multiple soft links, prescribed rotary actuation, and load-driven axial translation in a 47-coordinate structural model. At 60 rpm, the predicted mean swimming speed of approximately 13.0 body lengths per minute agreed with the reported experimental speed, while the branches underwent substantial compliant reconfiguration. These results support the use of strain-based structural reduction for predicting the coupled deformation and locomotion of articulated rigid–soft underwater systems.

SoRoLily provides a foundation for the computational design and shape optimization of underwater soft robots by capturing how geometry, material compliance, and actuation jointly influence deformation and hydrodynamic performance. Potential applications include tailoring body profiles, taper and stiffness distributions, and actuation parameters to improve propulsion, maneuverability, or efficiency performance. Further development will extend numerical convergence studies and experimental assessment across operating conditions and advance differentiation through the complete coupled framework. Together with WaterLily’s differentiable fluid formulation, this extension could enable gradient-based optimization of shape, material properties, and actuation, opening a path towards the systematic design of underwater systems that exploit compliance to achieve a desired fluid–structure response.

## Acknowledgements

This research was supported by the Center for Autonomous Robotic Systems (CARS), Khalifa University of Science and Technology (KUCARS). Additionally, this research was funded by Khalifa University of Science and Technology, Under Research & Innovation Grant, Award No. [RIG-2023-048]. Authors acknowledge the use of Khalifa University’s High-Performance Computing and Research Computing facilities (KU-HPC) in support of the computational aspects of this research.

## Declaration of competing interest

The authors declare that they have no known competing financial interests or personal relationships that could have influenced the work reported in this study.

## Data Availability

The SoRoLily source code is openly available on GitHub at https://github.com/mohammedtarnini/SoRoLily. The experimental data supporting this study are available from the corresponding author upon request.

**Table A.3**
All fluid-grid resolutions used for the convergence assessment. Comparison meshes are ordered from coarsest to finest. The finest mesh for each case is listed separately in bold as the numerical reference. Cell counts are listed in Cartesian coordinate order.

| Case | Comparison meshes | **Reference mesh** |
| --- | --- | --- |
| Turek–Hron FSI2 | $(128 \times 32)$, $(256 \times 64)$, $(512 \times 128)$, $(1024 \times 256)$ | $\mathbf{(2048 \times 512)}$ |
| Vertical rod | $(96 \times 24 \times 96)$, $(128 \times 32 \times 128)$, $(192 \times 48 \times 192)$, $(256 \times 64 \times 256)$, $(384 \times 96 \times 384)$ | $\mathbf{(512 \times 128 \times 512)}$ |
| Fish (2D) | $(768 \times 156)$, $(1024 \times 208)$, $(1536 \times 312)$, $(3072 \times 624)$ | $\mathbf{(6144 \times 1248)}$ |
| Fish (3D) | $(160 \times 80 \times 20)$, $(224 \times 112 \times 28)$, $(320 \times 160 \times 40)$, $(640 \times 320 \times 80)$ | $\mathbf{(1280 \times 640 \times 160)}$ |
| Rotating flagellum | $(60 \times 60 \times 48)$, $(80 \times 80 \times 64)$, $(120 \times 120 \times 96)$, $(160 \times 160 \times 128)$ | $\mathbf{(240 \times 240 \times 192)}$ |

## Credit authorship contribution statement

**Mohammed Tarnini:** Writing – original draft, Visualization, Validation, Software, Methodology, Investigation, Formal analysis, Data curation, Conceptualization. **Mrunal Kanti Mishra:** Methodology, Investigation. **Tobias Cook:** Software, Methodology. **Francesco Giorgio-Serchi:** Writing – review & editing, Supervision, Software. **Imran Afgan:** Writing – review & editing, Supervision, Methodology, Funding acquisition. **Federico Renda:** Writing – review & editing, Supervision, Methodology, Funding acquisition, Conceptualization.

## Declaration of generative AI and AI-assisted technologies in the manuscript preparation process

During the preparation of this manuscript, the authors used ChatGPT (OpenAI) to assist with drafting, editing, and organizing manuscript text. After using this tool, the authors reviewed and edited the content as needed and take full responsibility for the content of the published article.

## A. Grid Convergence Assessment

Fluid-grid convergence is assessed for the Turek–Hron FSI2 benchmark, the vertical rod under cross-flow and gravity, the two- and three-dimensional swimming fish, and the single rotating flagellum. These tests examine how the predicted structural and swimming responses change as the fluid grid is refined. For each configuration, the finest tested solution serves as the numerical reference, and the differences between that solution and the coarser-grid predictions are plotted in Figure A.10. Table A.3 lists all meshes used for each case, with the finest mesh identified as the numerical reference. The reference is a more highly resolved numerical solution, not an exact solution or an experimental measurement; its own discretization error is therefore not known from these comparisons alone.

The selected responses are the horizontal and vertical tip-oscillation amplitudes normalized by plate length for the Turek–Hron benchmark, the inclination angle for the vertical rod, and the parallel swimming velocity for both fish configurations. For the rotating flagellum, the response is the mean radial distance of the tip from the motor axis during the third rotation at 60 rpm, obtained by averaging the instantaneous tip-orbit radius between 2 and 3 seconds.

Figure A.10 shows decreasing differences from the reference solutions as the grid spacing is reduced for all five configurations. Both tip-amplitude errors decrease in the Turek–Hron case, as do the inclination-angle error for the rod, the swimming-velocity errors for the fish, and the mean tip-orbit-radius error for the flagellum. This consistent trend across passive deformation, active swimming, and driven rotation provides evidence that the selected coupled responses approach their respective finest-grid predictions under refinement. The convergence rates need not be identical because the cases involve different geometries, flow conditions, and response quantities. The finest-grid solutions nevertheless retain an unquantified discretization error, and these comparisons do not establish a formal order of accuracy.

The significance of these tests is that fluid-grid resolution affects the predicted structural motion as well as the surrounding flow. In the immersed-boundary coupling, the fluid velocity sampled at the body surface determines the interaction forces, which in turn modify deformation and locomotion. A coarse fluid grid can therefore alter the mechanical response even when the strain-based structural model is unchanged. Refinement tests help distinguish sensitivity to this numerical resolution from changes caused by material properties or actuation. They complement the strain-basis enrichment study in Figure 3(d), which examines a different source of approximation: the finite-dimensional structural representation. Demonstrating reduced sensitivity of deformation and swimming quantities is consequently more informative for the coupled framework than inspecting flow visualizations alone.

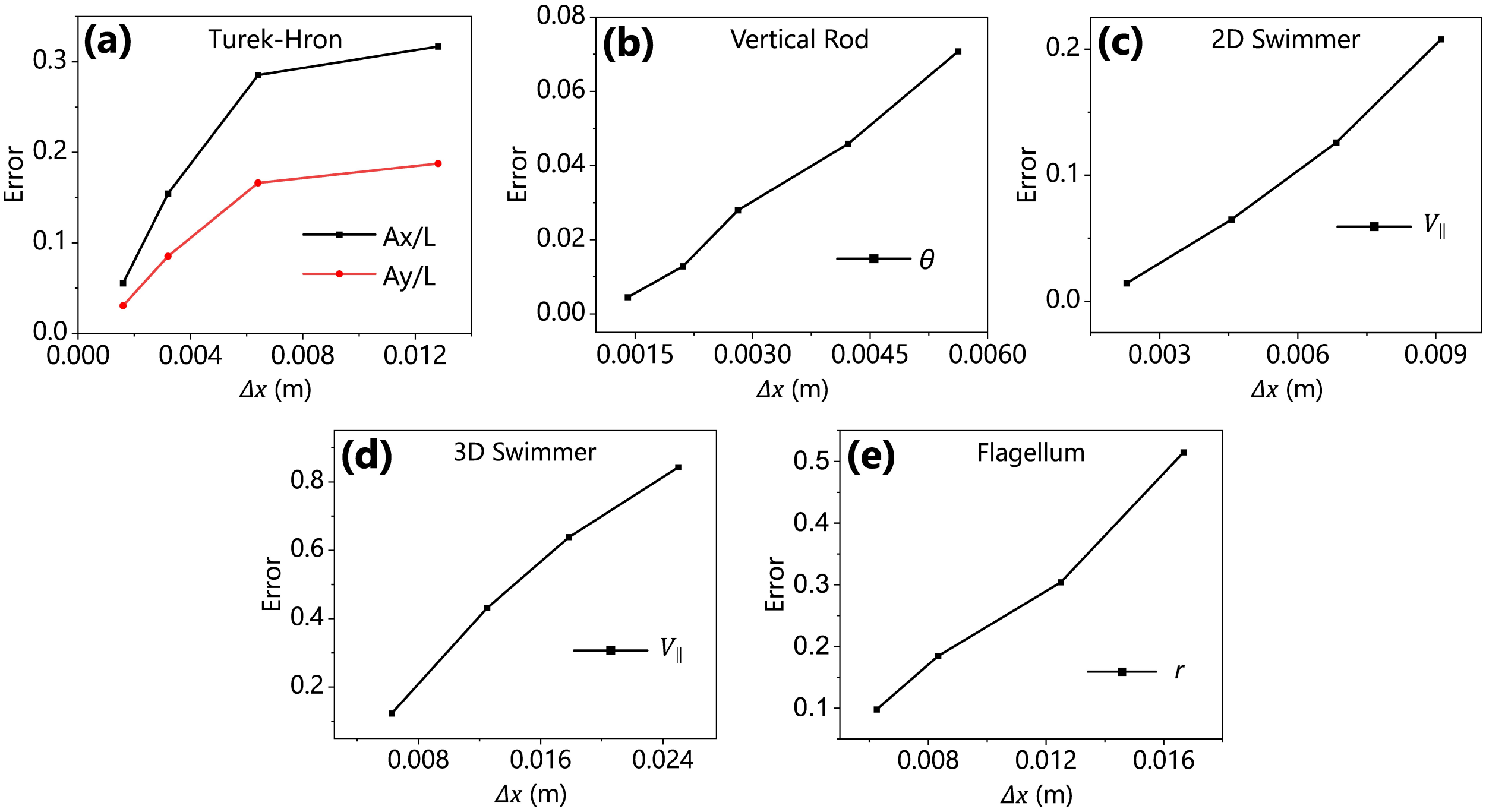

**Figure A.10:** Sensitivity of the predicted responses to fluid-grid refinement, using the finest tested solution as the numerical reference for each configuration. The panels show errors in (a) the horizontal and vertical tip-oscillation amplitudes normalized by plate length for the Turek–Hron benchmark; (b) the inclination angle of the vertical rod; (c,d) the parallel swimming velocities of the two- and three-dimensional fish; and (e) the mean tip-orbit radius of the flagellum during the third rotation at 60 rpm, averaged between 2 and 3 seconds.

The consistent reduction in error across all five configurations supports the numerical reliability of the coupled simulator for the deformation and swimming quantities examined. As the fluid grid is refined, the predictions approach their respective finest-grid solutions across passive bending, flow-induced oscillation, active swimming, and rotary actuation. This agreement in refinement behavior across different geometries and operating conditions strengthens confidence in the transfer of motion and loading between the fluid and structural models. Together with the benchmark comparisons and experimental assessment presented in the main text, these results provide complementary evidence that SoRoLily captures the principal coupled responses of the systems studied. The grid-convergence tests therefore strengthen the numerical basis for using the framework to investigate how structural compliance and actuation influence underwater soft robot behavior.